\documentclass[10pt,twocolumn,letterpaper]{article}
\usepackage[letterpaper,left=.8125in,right=.8125in,top=1in,bottom=1in,columnsep=.3125in,footskip=29pt]{geometry}
\usepackage[T1]{fontenc}
\usepackage{listings}
\usepackage{times,amsmath,amssymb,amsthm,graphicx,booktabs}
\usepackage{tikz,caption,titlesec}
\usepackage[numbers,sort&compress]{natbib}
\usepackage[hyperfootnotes=false,colorlinks=true,citecolor=teal!65!black,linkcolor=black,urlcolor=black]{hyperref}
\hypersetup{pdftitle={Selecting Reference Regions for Surface Inspection with Sharp Bounds on Mean Patch Deviation},pdfauthor={Roman V. Maitak, Petr A. Pylov}}
\newtheorem{proposition}{Proposition}
\newcommand{\R}{\mathbb R}
\newcommand{\norm}[1]{\lVert #1\rVert}
\titleformat{\section}{\large\bfseries}{\thesection.}{.35em}{}
\titleformat{\subsection}{\fontsize{11}{13}\selectfont\bfseries}{\thesubsection.}{.35em}{}
\titlespacing*{\section}{0pt}{10pt plus 2pt minus 2pt}{5pt}
\titlespacing*{\subsection}{0pt}{8pt plus 2pt minus 1pt}{4pt}
\usepackage{enumitem}
\setlist[itemize]{leftmargin=1.2em,topsep=3pt,itemsep=2pt,parsep=0pt}

\definecolor{target}{HTML}{00695E}
\definecolor{pose}{HTML}{843D73}
\definecolor{swap}{HTML}{C53152}
\definecolor{forward}{HTML}{2479BB}
\definecolor{nomode}{HTML}{B55C00}
\begin{document}
\twocolumn[{
\centering
\vspace*{33pt}
{\fontsize{14.4}{18}\selectfont\bfseries Selecting Reference Regions for Surface Inspection\\
with Sharp Bounds on Mean Patch Deviation\par}
\vspace{24pt}
{\large Roman V. Maitak\textsuperscript{\(\dagger\ast\)}\hspace{25mm}Petr A. Pylov\textsuperscript{\(\dagger\)}\par}
\vspace{3pt}
{\large T. F. Gorbachev Kuzbass State Technical University, Kemerovo, Russia\par}
\vspace{4pt}
{\small\begin{tabular}{@{}c@{\hspace{10mm}}c@{}}
\href{https://orcid.org/0009-0009-4353-6925}{ORCID 0009-0009-4353-6925}&\href{https://orcid.org/0000-0003-3214-6592}{ORCID 0000-0003-3214-6592}\\
\href{mailto:super-energy@mail.ru}{super-energy@mail.ru}&\href{mailto:gedrosten@mail.ru}{gedrosten@mail.ru}
\end{tabular}\par}
\vspace{14pt}
}]
\begingroup\renewcommand{\thefootnote}{\ensuremath{\dagger}}\footnotetext{These authors contributed equally to this work.}
\renewcommand{\thefootnote}{\ensuremath{\ast}}\footnotetext{Corresponding author}\endgroup
\begin{center}\large\bfseries Abstract\end{center}
\begingroup\itshape

Rigid alignment can absorb part of a surface deviation when the region under inspection also contributes to the fit. Holding out that region avoids direct leakage, but the choice of reference regions still controls how precisely its deviation can be recovered. We consider the sample mean of signed normal deviations over a prescribed patch, allowing its internal displacement field to be arbitrary. For a linearized pose model with shared error modes and a joint deterministic error budget, we derive the exact interval of means compatible with the observations. Its maximum half-width gives a target-specific criterion for selecting groups of reference samples. Across 108 synthetic inspection tasks, exhaustive selection of three out of fourteen regions gave a median worst-case half-width of 0.235 mm, compared with 0.438 mm for a pose-volume criterion. A local search that exchanges one region at a time recovered the optimal width in 68 tasks. For one unreliable reference group of unknown location, we show that the minimax error equals the largest clean half-width after two deletions. On five-region designs, optimizing for this failure reduced the median worst-case error from 1.360 to 0.633 mm. A separate spectral calculation gives the exact contribution of a bounded rotation to a fixed linear measurement. The results concern fixed correspondences and analytic surfaces. They do not establish scanner accuracy or conformity of manufactured parts.
\par\endgroup
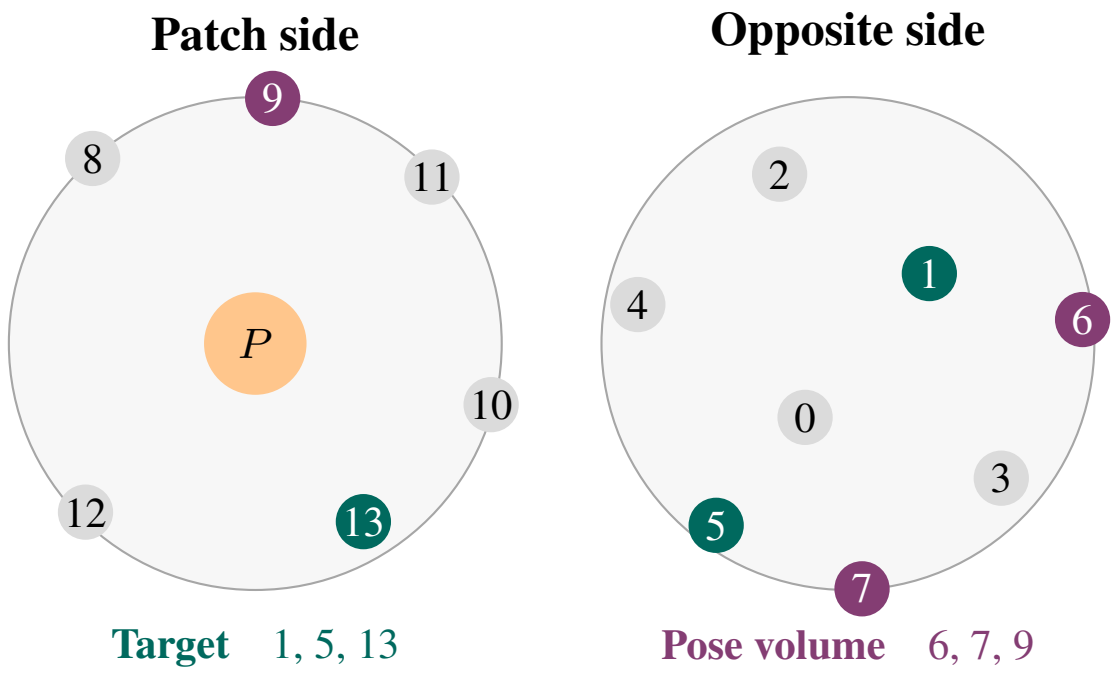
\begin{figure}[t]
\centering
\begin{tikzpicture}[x=1cm,y=1cm,font=\footnotesize]
\begin{scope}[shift={(0.0,0)}]
\draw[fill=black!3,draw=black!35] (0,0) circle (1.63);
\node[font=\small\bfseries] at (0,2.05) {Patch side};
\fill[orange!45] (0,0) circle (.339) node[black] {$P$};
\node[circle,inner sep=0pt,minimum size=10.4pt,fill=black!14,text=black] at (-1.0757,1.2242) {8};
\node[circle,inner sep=0pt,minimum size=10.4pt,fill=pose,text=white] at (0.1150,1.6214) {9};
\node[circle,inner sep=0pt,minimum size=10.4pt,fill=black!14,text=black] at (1.5599,-0.4042) {10};
\node[circle,inner sep=0pt,minimum size=10.4pt,fill=black!14,text=black] at (1.1686,1.1012) {11};
\node[circle,inner sep=0pt,minimum size=10.4pt,fill=black!14,text=black] at (-1.1231,-1.1152) {12};
\node[circle,inner sep=0pt,minimum size=10.4pt,fill=target,text=white] at (0.7150,-1.1781) {13};
\end{scope}
\begin{scope}[shift={(3.92,0)}]
\draw[fill=black!3,draw=black!35] (0,0) circle (1.63);
\node[font=\small\bfseries] at (0,2.05) {Opposite side};
\node[circle,inner sep=0pt,minimum size=10.4pt,fill=black!14,text=black] at (-0.2835,-0.4883) {0};
\node[circle,inner sep=0pt,minimum size=10.4pt,fill=target,text=white] at (0.5386,0.4629) {1};
\node[circle,inner sep=0pt,minimum size=10.4pt,fill=black!14,text=black] at (-0.4518,1.1203) {2};
\node[circle,inner sep=0pt,minimum size=10.4pt,fill=black!14,text=black] at (1.0144,-0.8906) {3};
\node[circle,inner sep=0pt,minimum size=10.4pt,fill=black!14,text=black] at (-1.3896,0.2580) {4};
\node[circle,inner sep=0pt,minimum size=10.4pt,fill=target,text=white] at (-0.8715,-1.2023) {5};
\node[circle,inner sep=0pt,minimum size=10.4pt,fill=pose,text=white] at (1.5521,0.1587) {6};
\node[circle,inner sep=0pt,minimum size=10.4pt,fill=pose,text=white] at (0.0933,-1.6224) {7};
\end{scope}
\node[target] at (0,-2.01) {\textbf{Target}\quad 1, 5, 13};
\node[pose] at (3.92,-2.01) {\textbf{Pose volume}\quad 6, 7, 9};
\end{tikzpicture}
\caption{Choosing three reference regions to measure the mean deviation of patch $P$. Both views show the same parameter sphere from opposite sides. The target design (green) gives a worst-case half-width of 0.158 mm, compared with 0.564 mm for the pose-volume design (purple). This example has the largest ratio among the 108 synthetic tasks. The numbered markers identify candidate centres and are not drawn to scale.}
\label{fig:example}
\end{figure}

\section{Introduction}
Consider a printed anatomical model with an outlet whose average outward displacement must be checked against a nominal surface. A scan contains both manufacturing deviations and a rigid displacement relative to the design frame. Translating or rotating the scan to reduce its overall residual can reduce the very displacement being measured. A second difficulty remains even if the outlet is excluded from the fit. A small angular uncertainty in the reference region can lead to a substantial normal offset at the outlet.

This problem arises in the inspection stage of image-based manufacturing, after segmentation, surface construction and printing~\cite{medical,rsna}. Praniewicz et al.~\cite{am} showed experimentally that sampling for registration affects the evaluation of additively manufactured components. The reference regions available for a measurement may be restricted by access, occlusion or the need to keep a feature out of the fit. We ask which groups of reference samples to acquire when the budget is fixed and the feature of interest is known in advance.

The distinction between the quality of a fit and the error at a target is well established in rigid registration~\cite{tre}. Stable sampling for iterative closest point (ICP) alignment uses the geometry of the pose constraints~\cite{gelfand}. Covariance analyses also distinguish point-to-plane from point-to-point objectives and clarify the effects of rematching~\cite{bonnabel}. Our analysis starts after a coarse alignment with fixed normal correspondences. Its target is a scalar surface measurement whose value may vary arbitrarily within a specified patch.

The mathematical tools come from optimal recovery~\cite{donoho} and design for a linear contrast, often called $c$-optimal design~\cite{elfving}. Group selection under correlated errors is related to sensor placement~\cite{kim}. We use an ellipsoid as a set of admissible errors without assigning a probability distribution. The construction couples a held-out surface measurement to shared errors affecting both the measured patch and its references. It gives an observation-dependent interval, a design objective available before scanning and a test of when a linearized pose description ceases to be adequate.

Three questions motivate the analysis. First, how much uncertainty remains after the reference samples have been observed? Second, which regions should be acquired if one of them might be unusable? Third, how much of the apparent patch error can arise from a residual rotation that is too large for the linear approximation? Each question leads to a different design criterion. We keep the measured quantity fixed across these comparisons.

We derive an exact worst-case distinction between a missing reference with a known location and an unreliable reference whose location is unknown. We also obtain the range of the rotation contribution by diagonalizing a symmetric matrix of order three. The latter result allows the centre of the interval to move when the attainable errors are asymmetric. We check the formulas on analytic surfaces by constructing examples that attain the bounds.

\section{Inspection context and related work}
\subsection{What the measurement represents}
A nominal surface for an individual part can be several processing steps removed from its source image. For a hollow model it may include an offset surface, added material around openings, or regions altered to accommodate a build process. Each choice changes the meaning of a comparison against the scan. A deviation from the production model measures a different quantity from a deviation from an anatomical boundary. Even a perfectly measured printed part can reproduce an error in the production model.

We take the approved production geometry as the reference. The measured patch and the regions eligible for registration are specified on that geometry. In an outlet example, the patch could be a strip on the outer wall near the opening. Its displacement would be measured along outward normals. An approximately uniform outward displacement on a cylindrical strip would give a positive reading. A tilted opening could give a small mean and large opposing deviations on its two sides. The mean is useful only when the specification calls for that particular contrast.

A second example is comparison of two accessible regions on opposite sides of a shell. If the objective is the change in separation along a fixed direction, normals and signs must first be made consistent with the direction. A difference of two normal averages can otherwise measure either an increase or a decrease in separation depending on the convention for the inner surface. Section~\ref{sec:multiple} explains how to define such contrasts. The numerical tests use a single patch with uniform sample weights.

\subsection{Where to sample and where to register}
Surface inspection combines the choice of a sampling pattern with evaluation of a geometric requirement. Shen et al.~\cite{shen} review this relationship for contact measurement. Ren et al.~\cite{ren} guide sampling on complex surfaces with a generative surface model. Poniatowska~\cite{pon} studies the use of critical regions to locate large deviations. These approaches highlight how the inspected feature should affect acquisition.

Our allocation problem starts one step later. The measurement locations on the feature are already fixed. The design variables are locations elsewhere on the object that resolve the nuisance parameters. Spending a point on the feature may improve spatial coverage but can do little for an uncertain pose. Spending it on a reference can improve the pose while leaving a narrow defect entirely unsampled. The proposed criterion accounts only for the second effect.

The registration literature offers different ways of exploiting surface structure. The iterative closest point method alternates correspondence and transformation updates~\cite{besl}. A linearized point-to-plane step uses the local tangent approximation~\cite{low}. Stable sampling~\cite{gelfand} improves constraints on rigid motion. Robust estimation of a rigid transformation in the presence of outliers is a separate objective, exemplified by TEASER~\cite{teaser}. We take the correspondence set as an input. This allows an exact analysis of error propagation in a scalar output, but it omits the possibility that the nearest surface element will change after a pose update.

\subsection{Bounded uncertainty and experimental design}
A set of compatible parameters can be propagated from a measurement equation and bounds on its errors~\cite{schweppe,milanese}. For the present model the projection of that set onto the measurement axis has a simple form. The common error modes couple the reference coordinates to the patch. Eliminating them as if they affected only the references generally leads to the wrong output uncertainty.

There is a useful connection with linear experimental design. A design optimized for one contrast can differ substantially from one that reduces the volume of the parameter uncertainty set. This distinction persists with dependent observations~\cite{holland}. Convex relaxations of sensor selection~\cite{joshi} can provide bounds at larger scales. Here the small candidate pool permits direct enumeration and comparison with inexpensive search methods. Equal acquisition cost within a group and a fixed group cardinality are assumptions of the numerical comparison.

A related issue arises in reconstruction with unreliable channels. Two explanations of the same observations may exclude different subsets of measurements. The resulting factor of two in the number of compromised channels is familiar from sparse error correction and state estimation~\cite{fawzi}. We use the overlap of the two credible reference sets to obtain a quantitative radius for a single patch under bounded clean errors. The proof also gives a pair of configurations with identical recorded data and extremal true patch means.

\begin{table*}[t]
\centering\small
\caption{Questions that arise when designing a surface inspection. Each row specifies which information a decision uses.}
\label{tab:questions}
\begin{tabular}{@{}p{.225\linewidth}p{.305\linewidth}p{.405\linewidth}@{}}
\toprule
Decision & Information available & Quantity to evaluate\\
\midrule
Plan reference locations & Nominal samples, normals, mode basis, error scales & Maximum half-width for the chosen patch before data collection\\[2pt]
Accept a measured mean & Observed signed offsets and a valid correspondence set & Conditional interval and its intersection with the tolerance limits\\[2pt]
Plan for a missing region & Maximum number of flagged losses & Worst remaining half-width after deletion of the flagged groups\\[2pt]
Plan for a hidden fault & Maximum number of arbitrary faulty groups & Largest ambiguity between two explanations of the same data\\[2pt]
Bound a finite rotation & Independent angle limit and a fixed linear readout & Eigenvalue range of a signed geometric moment, including its centre shift\\
\bottomrule
\end{tabular}
\end{table*}

\subsection{Use of an interval in a manufacturing decision}
Conformity assessment requires a stated specification, measurement model and decision rule~\cite{jcgm}. In the calculations below the set of admissible errors is assumed to be known. Feasibility means compatibility with that set. A point can be feasible yet physically implausible under a particular stochastic model. Conversely, a physically possible error may lie outside an inadequately calibrated ellipsoid.

Our numerical tables report deterministic widths for specified geometries and decision counts on a finite grid. No coverage probability is attached to the interval. In particular, a factor of 1.96 does not appear in the construction. An application requiring a probabilistic statement would need a model for how often all the assumptions, including correspondence and the bound on the number of faults, hold together. Table~\ref{tab:questions} summarizes the decisions for which different subsets of these assumptions are needed.

\section{Surface measurement model}
\subsection{Target and nuisance terms}
Let $P$ contain $m$ points on a prescribed patch and let $D$ be a disjoint set of reference points. The reference surface is assumed to be nominal up to the stated error model. For each nominal point $p_i\in\R^3$ with unit normal $n_i$, observe a signed offset $y_i$ along $n_i$ in millimetres. Define
\begin{equation}
 a_i^\top=\left[n_i^\top,\ (p_i\times n_i)^\top/\ell\right],
 \qquad q=(t^\top,\ell\omega^\top)^\top ,
\end{equation}
where $t$ is translation, $\omega$ is an infinitesimal rotation in radians and $\ell$ is a fixed conditioning length. Then $a_i^\top q=n_i^\top(t+\omega\times p_i)$. Stack the rows in $A$. Let $B$ be a known matrix of shared error modes in millimetres with dimensionless coefficients $c$. With $X=[A\ B]$ and $z=(q^\top,c^\top)^\top$, write
\begin{gather}
 y_D=X_Dz+e_D,\quad  y_P=X_Pz+d+e_P,\label{model}\\
 \norm{c}^2+s^{-2}(\norm{e_D}^2+\norm{e_P}^2)\leq 1,\qquad s>0 .\label{budget}
\end{gather}
All norms are Euclidean. The vector $d$ contains the physical deviations of interest. We leave its entries unrestricted. In particular, an actual manufacturing distortion on the patch must not be assigned to an error mode unless the intended measurement explicitly removes it.

Set $u=\mathbf 1_m/m$, $\mu=u^\top d$, $\bar y=u^\top y_P$ and $g=X_P^\top u$. The target is a sample mean. It is not an area average for irregular sampling, and it cannot certify extreme deviations or wall thickness. Opposite signs can cancel. Quadrature weights can replace $u$ if an area average is required. The parameter $s$ bounds an aggregate residual norm. Treating it as a per-point standard deviation would change both the interpretation and the design.

\subsection{A diagnostic for fitting through the patch}
Suppose a conventional rigid fit ignores $B$ and uses $P$ and $D$ together. For a unit constant displacement on $P$ and zero elsewhere, let $l$ denote the patch indicator on this union. The mean residual on $P$ after the fit equals
\begin{equation}
 \gamma=\frac{l^\top(I-AA^\dagger)l}{m}
       =\frac{\norm{(I-AA^\dagger)l}^2}{m}\in[0,1].
 \label{gain}
\end{equation}
Here $\dagger$ denotes the Moore--Penrose inverse. The identity follows from symmetry and idempotence of the orthogonal projector. A low $\gamma$ indicates that the sampled displacement resembles a rigid motion in normal coordinates. The value depends on how the patch and reference points are weighted. It cannot be transferred to a scan sampled at a different density.

\section{Exact feasible interval and reference selection}
Write $\Lambda=\mathrm{diag}(0_{6\times6},I)$, with one identity coordinate for each error mode. Define
\begin{gather}
 M=\Lambda+s^{-2}X_D^\top X_D,\quad 
 \hat z=M^{-1}X_D^\top y_D/s^2,\label{info}\\
 r=s^{-2}\norm{y_D-X_D\hat z}^2+\hat z^\top\Lambda\hat z,\notag\\
 h_D^2=s^2/m+g^\top M^{-1}g .\label{radius}
\end{gather}
Initially assume that $A_D$ has rank six, so that $M$ is positive definite. All quantities in $h_D$ are available from the planned sample geometry and the error specification.

\begin{proposition}\label{mainprop}
For $r>1$ the observations are infeasible under \eqref{model}--\eqref{budget}. For $r\leq1$ the set of all possible values of $\mu$ is the closed interval
\begin{equation}
 [\hat\mu-h_D\sqrt{1-r},\ \hat\mu+h_D\sqrt{1-r}],
 \label{interval}
\end{equation}
where $\hat\mu=\bar y-g^\top\hat z$. The maximum absolute error of the midpoint over the model is $h_D$. No estimator based on the same observations has smaller worst-case absolute error.
\end{proposition}
\begin{proof}
For any $z$ and $e_P$, the patch equation determines $d$ without imposing another constraint. Completing the square in the reference equation leaves
\[
 (z-\hat z)^\top M(z-\hat z)+s^{-2}\norm{e_P}^2\leq 1-r .
\]
The error $\hat\mu-\mu=g^\top(z-\hat z)+u^\top e_P$ is a linear functional on this ellipsoid. Cauchy--Schwarz gives the stated half-width because $\norm{u}^2=1/m$. Both endpoints are attained by taking
\[
 z-\hat z=\lambda M^{-1}g,\quad e_P=\lambda s^2u,\quad
 \lambda=\pm\sqrt{1-r}/h_D .
\]
Convexity supplies the intermediate values. Taking $y_D=0$ gives $r=0$. At the same fixed $y_P$ the two endpoints then correspond to indistinguishable observations with means $2h_D$ apart. At least one error of any estimate must be at least $h_D$.
\end{proof}

If $M$ is singular, any component of $g$ along its null space makes the target unbounded. Otherwise all minimizers agree on $g^\top\hat z$ and the same proof on the range of $M$ uses $M^\dagger$. A planar reference can therefore leave some rigid motions undetermined without necessarily destroying the scalar measurement. For instance, copies of the same plane with a common normal and patch centroid coincident with the reference centroid are insensitive in their mean to in-plane translation and rotation about the normal.

For a symmetric bound $[-\tau,\tau]$ on the mean, accept when the entire interval lies inside the bound and reject when it lies strictly outside on one side. An overlap at only one limit requires review unless the full interval is inside. Infeasible data trigger a separate model check. These decisions are conditional on the deterministic budget and refer only to the stated mean.

\subsection{A direct expression for the uncertainty budget}
The midpoint in~\eqref{interval} is a contrast of the observations. Writing it as a sum of sample contributions clarifies what remains uncertain even with perfect knowledge of the design geometry. Let $u$ for now be any prescribed vector of patch weights. Define
\begin{equation}
 a=A_P^\top u,\qquad b=B_P^\top u,\qquad
 g=\begin{bmatrix}a\\b\end{bmatrix}.
\end{equation}
Consider a linear measurement $u^\top y_P-w^\top y_D$. A change to a single component of $d$ alters only the corresponding patch observation. Since each entry of $d$ may have arbitrary magnitude, any linear estimator of finite worst-case error must have exactly the coefficients $u$ on the patch. Similarly, unbounded pose parameters force
\begin{equation}
 A_D^\top w=a.\label{balance}
\end{equation}
The first three components of this condition balance the weighted normals. The last three balance their moments about the chosen origin. Negative reference weights are allowed. Their presence can indicate extrapolation even when the measured patch lies within the bounding box of the object.

\begin{proposition}\label{dual}
For any weights satisfying~\eqref{balance}, the maximum absolute error of the contrast is
\begin{equation}
 H(w)=\sqrt{s^2(\norm{u}^2+\norm{w}^2)
                 +\norm{b-B_D^\top w}^2}.\label{H}
\end{equation}
For nonsingular $M$, its unique minimizer is
\begin{equation}
 w_* = s^{-2}X_DM^{-1}g.\label{wstar}
\end{equation}
The squared minimum equals $s^2\norm{u}^2+g^\top M^{-1}g$.
\end{proposition}
\begin{proof}
Substitution cancels the pose. The remaining error is the inner product of $(c,e_P/s,e_D/s)$ with the vector
\[
 (b-B_D^\top w,\ su,\ -sw).
\]
The maximum over a unit Euclidean ball equals the norm of this vector, attained by taking the unknown error parallel to it. To verify optimality, split $M^{-1}g$ into components $(v_q,v_c)$. Multiplication by $M$ gives
\[
 A_D^\top w_*=a,\qquad B_D^\top w_*+v_c=b.
\]
For an alternative $w_*+z$ satisfying~\eqref{balance}, $A_D^\top z=0$. The cross term in the difference of the squared objectives is
\[
 2z^\top(s^2w_*-B_Dv_c)=2z^\top A_Dv_q=0.
\]
The remaining increase is $s^2\norm{z}^2+\norm{B_D^\top z}^2$, strictly positive for $z\ne0$. Finally
\[
 s^2\norm{w_*}^2+\norm{v_c}^2
 = (M^{-1}g)^\top M(M^{-1}g).
\]
\end{proof}

Equation~\eqref{H} separates three contributions. The patch term is fixed by the requested output. The reference term increases when the weights must extrapolate. The last term measures how closely the weighted references reproduce the common error modes present at the target. A large mode at every point need not be harmful if its values cancel in the contrast.

For example, suppose the only mode is a constant offset and the reference weights sum to one. This mode adds zero to the squared error. Conversely, exact balance of rigid motion does not in general enforce a unit sum on a curved surface. A constant normal offset then has an effect even though the weights remove all translations. This distinction is important for surface scans because a translation has a position-dependent projection onto the local normals.

\subsection{Diagnosing loss of identifiability}
When the pose matrix is deficient, a practical test for a finite scalar bound is to project $a$ onto the row space of $A_D$. Any component outside this space represents the effect of a pose that changes the measurement without changing a single reference observation. The error modes cannot restore identifiability of such a pose because $c$ can remain fixed. Conversely, when the projection residual vanishes,~\eqref{balance} has a solution with finite~\eqref{H}.

A concrete case is a plane with normal along the third axis. Ignore the shared modes and place the origin at the reference centroid. The relevant translation and tilt columns can be written as $(1,y,-x)$ after a change of units. For $n$ references with centred coordinate matrix $F$ whose rows are $(y_i,-x_i)$, let $f$ be the analogous two-vector at the patch centroid. Assuming both tilt directions are resolved,
\begin{equation}
 h_D^2=s^2\left(\frac1m+\frac1n+
                    f^\top(F^\top F)^{-1}f\right).
 \label{plane}
\end{equation}
To see this, the constant column is orthogonal to all centred columns. The normal matrix on the three observable components is block diagonal. The desired mean is acted upon by $(1,f^\top)$, giving~\eqref{plane}. The other three pose parameters may be left entirely unobserved.

For four references at $(\pm L,\pm L)$ with $L>0$, the last term is $\norm{f}^2/(4L^2)$. A target two half-spans from the centre adds one full squared residual scale. Increasing the number of samples at the centre affects the translation term but leaves the tilt lever arm essentially unchanged. An acquisition planner using only the count of available points would miss that effect.

\subsection{Several measurements from one alignment}
\label{sec:multiple}
Let the patch consist of all points used for $p$ reported measurements, and place their weight vectors in the columns of $U_P\in\R^{m\times p}$. Some columns may overlap. For a fixed data record, define
\begin{align}
 G&=X_P^\top U_P,\qquad
 \hat m=U_P^\top y_P-G^\top\hat z,\\
 K_P&=s^2 U_P^\top U_P+G^\top M^{-1}G .
\end{align}
For any vector $l$ of output weights the exact half-width of $l^\top U_P^\top d$ is
\begin{equation}
 \sqrt{(1-r)\,l^\top K_Pl}.\label{multi}
\end{equation}
This follows directly by applying Proposition~\ref{mainprop} to $u=U_Pl$. Since the error set is a linear image of a ball, these support values describe the entire joint ellipsoid, including lower-dimensional cases. If two outputs share the same error contribution, differencing can cancel most of it. Adding their separate half-widths would conceal this gain.

For a collection of limits on individual means, a simple objective is $\max_i\sqrt{(K_P)_{ii}}/\tau_i$ for positive tolerances $\tau_i$. If instead the requirement involves the Euclidean norm of a vector of errors, the largest eigenvalue determines the squared worst-case norm before observing data. These objectives can favour different subsets. Our single-output comparison does not optimize either of these multiple-output criteria.

\subsection{How the choice of weights changes the target}
Suppose a quadrature rule assigns nonnegative surface areas $a_i'$ to the patch samples. Normalizing by the total area changes the patch error term to $s^2/m_{\rm eff}$, where
\[
 m_{\rm eff}=\frac{(\sum_i a_i')^2}{\sum_i(a_i')^2}.
\]
Cauchy--Schwarz gives $m_{\rm eff}\le m$. More importantly, the vector $g$ also changes. Correcting only the patch term while retaining the original design weights can leave a nonzero pose response. A revised output definition therefore requires repeating the balance check and, if possible, the design search.

A quadrature-weighted interval still pertains to the discrete measurement. For extension to a continuous surface one can add a separately justified quadrature allowance. For instance, suppose a disjoint cell partition is known, the assigned sample in each cell is within geodesic distance $\delta_i$ of every point in that cell, and the scalar deviation is $L$-Lipschitz in that distance. Integration of the pointwise difference over each cell bounds the additional mean error by $L\sum_i u_i\delta_i$. No such regularity assumption is used for the reported experiments.

\subsection{Selecting groups of samples}
Let $X_j$ collect the rows of candidate region $j$. For a subset $S$ of $k$ regions, compute $M_S=\Lambda+\sum_{j\in S}X_j^\top X_j/s^2$. Select a subset minimizing $h_D$ in~\eqref{radius}. With $U=X_j/s$, the decrease in squared half-width on adding a region to a nonsingular design is
\begin{equation}
 h_S^2-h_{S\cup\{j\}}^2
  =b_j^\top(I+UM_S^{-1}U^\top)^{-1}b_j.
 \label{decrease}
\end{equation}
Here $b_j=UM_S^{-1}g$. The matrix inversion lemma gives~\eqref{decrease}. It explains why a region can improve pose conditioning yet have little effect on the requested measurement. Only the projection onto $M_S^{-1}g$ contributes. Nonnegative gain alone does not establish an approximation guarantee for forward selection.

For $J$ groups and $b$ columns of $X$, an exhaustive implementation can precompute each group matrix and score $\binom{J}{k}$ subsets with $O(kb^2+b^3)$ work per subset. A forward search adds the best available group at each step. An exchange search starts from that result and replaces one selected group by one unselected group when this lowers the width. A full exchange pass scores $k(J-k)$ candidates. The numerical implementation uses linear solves. Near degeneracy, rank-revealing factorizations of the augmented data matrix are preferable to normal equations.

\section{Missing and unreliable reference regions}
\label{sec:fault}
\subsection{Two kinds of unavailable information}
A reference scanner can signal that a region was occluded. In that case the inspection software knows which measurements to omit. An incorrectly assigned correspondence or a locally displaced reference can be more difficult to handle. The offsets can appear consistent with a different pose. It may be possible to explain the data equally well by excluding either of two regions, leading to different patch measurements.

We analyze these two cases using groups of rows. A group is acquired as a unit and may contain several samples. For a fixed list of groups $S$, write $h(S)$ for the maximum half-width evaluated on its rows. Use the value $+\infty$ if the target cannot be estimated. For $j\ge0$ define the deletion score
\begin{equation}
 R_j(S)=\max_{\substack{F\subseteq S\\|F|\le j}} h(S\setminus F).
 \label{del}
\end{equation}
Since extra rows can always be given zero weight in~\eqref{balance}, adding a group cannot increase the minimum in~\eqref{H}. It is therefore sufficient to evaluate deletions of exactly $\min(j,|S|)$ groups. For known losses of at most $q$ groups, the design objective is $R_q(S)$. After observing the actual loss pattern, one uses only the remaining rows.

For a hidden fault, up to $q$ acquired groups may return arbitrary offsets. The measurement locations, nominal normals and group identities remain known. The patch is trusted up to the clean measurement budget. The clean references and patch jointly satisfy~\eqref{budget}. No energy is charged to discarded groups. This model covers a whole region being wrongly measured but excludes faults that move the patch itself or change the nominal design.

\subsection{Conditional inference under a hidden fault}
For each hypothesis $F$ about the faulty groups, remove those rows and compute the interval of Proposition~\ref{mainprop}. Denote the resulting interval by $I_F(y)$ and set it to the empty set when the residual test fails. The possible means are exactly
\begin{equation}
 \mathcal J_q(y)=
 \bigcup_{\substack{F\subseteq S\\ |F|\le q}} I_F(y).
 \label{union}
\end{equation}
Every compatible record has some actual faulty set and therefore gives a value in this union. Conversely, any compatible clean explanation extends to the whole record by assigning the discarded observations their measured values. Deleting additional rows can only enlarge the feasible set of means. It again suffices to test the maximal deletion size.

The union need not be connected. If nonempty and bounded, its smallest enclosing interval has endpoints $L_q=\min\mathcal J_q$ and $U_q=\max\mathcal J_q$. The midpoint minimizes maximum absolute error even when it lies in a gap. An application that must report an attainable value can instead project the midpoint onto the nearest component. That restriction may increase the worst-case error and is not imposed here.

For a two-sided specification, conformity follows if every component lies inside the allowed interval. Nonconformity follows if every component is disjoint from it. For example, two separated components on opposite sides of the tolerance band can prove nonconformity although their enclosing interval spans the entire band. A program should retain the component list for this decision. When all components are empty, the appropriate response is to check the model and the measurements.

\begin{figure}[tb]
\centering
\begin{tikzpicture}[x=.78cm,y=.60cm,font=\footnotesize]
\fill[target!10] (3,-.25) rectangle (6,3.55);
\draw[gray,dashed] (3,-.32)--(3,3.55);
\draw[gray,dashed] (6,-.32)--(6,3.55);
\foreach \a/\b/\y/\lab in {1/2.4/3/F_1,6.6/8/2/F_2,1/8/.5/{\mathrm{hull}}}{
\draw[very thick,pose] (\a,\y)--(\b,\y);
\foreach \i in {\a,\b}{\fill[pose] (\i,\y) circle (1.55pt);}
\node[anchor=east] at (.75,\y) {$\lab$};}
\node[target] at (4.5,2.5) {Allowed};
\draw[->] (.7,-.25)--(8.65,-.25);
\node[below] at (3,-.25) {$-\tau$};
\node[below] at (6,-.25) {$\tau$};
\node[below] at (8.4,-.25) {$\mu$};
\end{tikzpicture}
\caption{Illustrative disjoint intervals under two possible omission patterns. The hull suffices for minimax estimation. The two components retain the additional information needed to exclude all allowed means.}
\end{figure}
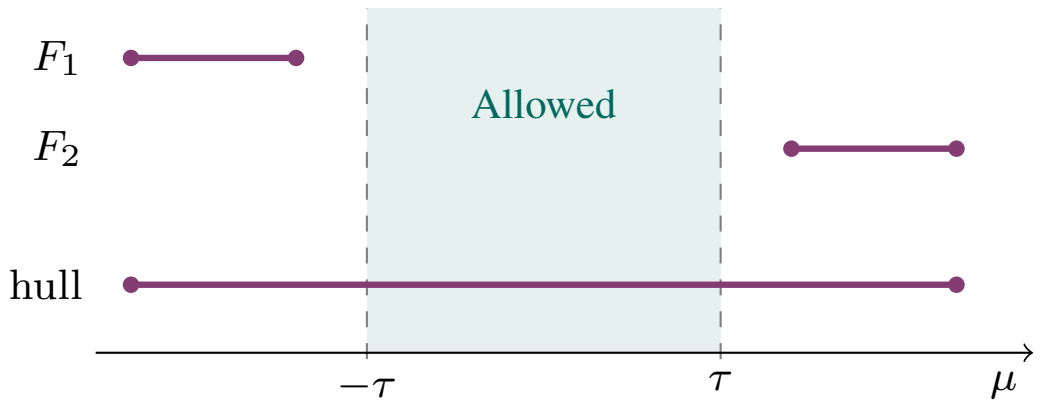

\begin{proposition}\label{faultprop}
For at most $q$ arbitrary reference-group faults, the worst-case absolute error of the optimal estimator of the patch mean is $R_{2q}(S)$. When finite, the bound is attained by the midpoint of the enclosing interval of~\eqref{union}.
\end{proposition}
\begin{proof}
Consider two feasible explanations of the same complete data, with discarded groups $F_1$ and $F_2$. Both fit the patch and the references in $T=S\setminus(F_1\cup F_2)$. Restricting their error vectors to the common observations cannot increase their energy. Their means therefore belong to a single clean interval on $T$. The distance between them is at most $2h(T)\le2R_{2q}(S)$. Taking the extreme values of the union proves the upper bound.

For the reverse inequality, choose a deletion set realizing the maximum in~\eqref{del} with $j=2q$ and partition it into $F_1,F_2$ of size at most $q$. On the common groups $T$ and on the patch take zero observations. Proposition~\ref{mainprop} supplies two compatible clean configurations with means $-h(T)$ and $h(T)$. Extend the first configuration to $F_2$ by evaluating its systematic terms with zero added residual. Extend the second configuration in the same way to $F_1$. The two sets of extra observations do not overlap. Each configuration can explain the resulting record by declaring its own excluded set faulty. Neither has spent any additional clean energy. An estimator sees identical inputs in the two cases, so one of its errors must be at least $h(T)$. If the common target is unbounded, a null direction yields the same construction with arbitrarily separated means.
\end{proof}

\subsection{Implications for data acquisition}
The result is a planning statement over all possible records. It does not instruct the inspector to discard two measured regions when one fault is suspected. In a five-region measurement with one hidden fault, each conditional fit uses four regions. Three-region fits enter the worst-case design because two different four-region fits can share only three regions. If the faulty region is identified by an independent diagnostic, four-region fits suffice in planning as well.

More generally, if $e$ missing groups are flagged and $q$ further groups may be unreliable, the planning radius is $R_{e+2q}(S)$ when all loss patterns are allowed. To see this, first delete the common flagged losses. The proof of Proposition~\ref{faultprop} applies on the remaining groups. Maximizing over the original losses is equivalent to maximizing over the combined deletion set. When the possible losses have a known spatial structure, the maximization should instead range over unions of admissible patterns. For example, adjacent regions behind the same obstruction may be lost together.

\subsection{A minimal example}
Take a single unknown normal translation and three scalar reference readings, no common modes, one patch observation and $s=1$. The clean mean estimate subtracts the reference average from the patch observation. With $n$ clean references its maximum half-width is $\sqrt{1+1/n}$. With three readings this is $\sqrt{4/3}$. One known loss increases it to $\sqrt{3/2}$, while one hidden fault gives $\sqrt{2}$.

The latter value can be checked without a numerical solver. Set the patch observation to zero and the reference readings to $0,1/\sqrt{2},-1/\sqrt{2}$. In one explanation the translation is $1/\sqrt{2}$. The common zero reference uses error $-1/\sqrt{2}$, the positive reference has zero error, and the negative reference is discarded. A patch error of $1/\sqrt{2}$ gives a true deviation of $-\sqrt{2}$. Reversing the signs and exchanging the roles of the last two references gives $+\sqrt{2}$. Both configurations have exactly unit error energy.

This example illustrates why fitting the subset with the smallest residual can give an unjustifiably narrow interval. The two relevant fits have identical residuals and different implied means. A tie-breaking convention chooses one explanation without observing anything that distinguishes the two.

\section{Finite residual rotation}
\subsection{An initial bound from the Taylor remainder}
The linear pose term has a predictable failure mode. Suppose the exact rigid part contributes $n_i^\top(t+(R-I)p_i)$ and the remaining terms in \eqref{model} are additive in the nominal frame. Assume the rotation angle is at most $\theta$ radians. Write $w=X_D M^{-1}g/s^2$, so $\hat\mu=\bar y-w^\top y_D$. The remainder after the linear rotation term has magnitude at most $\theta^2\norm{p_i}/2$ at each sample. Indeed, for $R=\exp K$ with $K$ skew symmetric, integrate the second derivative of $\exp(tK)$ on $[0,1]$ and use orthogonality and $\norm{K}_2\leq\theta$. Consequently,
\begin{equation}
 |\hat\mu-\mu|\leq h_D+
 \frac{\theta^2}{2}\left(\frac1m\sum_{i\in P}\norm{p_i}
                 +\sum_{i\in D}|w_i|\norm{p_i}\right).
 \label{rot}
\end{equation}
The first term is the unconditional bound. Using the conditional factor $\sqrt{1-r}$ here would require a separate allocation of the nonlinear remainder. Equation~\eqref{rot} excludes correspondence changes, errors in normals and cross terms from rotating a pre-existing displacement field. A tight residual pose bound or renewed alignment can be more useful than a wide correction.

\subsection{Exact range of the rigid rotation term}
\label{sec:spectral}
The sum of individual remainder bounds in~\eqref{rot} treats each sample as if it could move independently in the most adverse direction. A rigid rotation has a common axis and a common angle. We can exploit this restriction while retaining the same linear readout.

Use coefficients $\alpha_i=u_i$ on the patch and $\alpha_i=-w_i$ on the references. Here $w$ satisfies~\eqref{balance}. For a rotation matrix $R$, the excess in the readout due solely to the rigid motion is
\begin{equation}
 b_R=\sum_i\alpha_i n_i^\top(R-I)p_i.
\end{equation}
The sum runs over all acquired samples. A translation has zero effect. Define
\begin{align}
 T &=\frac12\sum_i\alpha_i(p_i n_i^\top+n_i p_i^\top),\\
 J &= T-\mathrm{tr}(T)I_3 .
 \label{tensor}
\end{align}
Both matrices have dimensions of length. Their eigenvalues need not be positive. In particular, $T$ is a signed moment of the nominal geometry, with signs determined by the readout.

\begin{proposition}\label{rotprop}
Assume that the exact pose contribution is additive in the nominal frame and that the angle of $R$ is at most $\theta\in[0,\pi]$. Set $\kappa=1-\cos\theta$ and
\[
 l=\min(0,\lambda_{\min}(J)),\quad
 v=\max(0,\lambda_{\max}(J)).
\]
The set of attainable rotation contributions is exactly $[\kappa l,\kappa v]$. For the fixed linear readout $\tilde\mu=u^\top y_P-w^\top y_D$, the following interval contains the true mean:
\begin{equation}
 [\tilde\mu-H(w)-\kappa v,\ 
   \tilde\mu+H(w)-\kappa l].
 \label{sharp}
\end{equation}
No smaller fixed pair of one-sided allowances about this readout works uniformly under these assumptions.
\end{proposition}
\begin{proof}
For unit axis $a$ let $Kx=a\times x$. The Rodrigues representation~\cite{lynch} gives
\[
 R-I=(\sin\phi)K+(1-\cos\phi)(aa^\top-I)
\]
at angle $\phi$. The coefficient of the sine term is
$a^\top\sum_i\alpha_i(p_i\times n_i)=0$ by the rotational part of~\eqref{balance}. The remaining term is
\begin{equation}
 b_R=(1-\cos\phi)a^\top Ja .\label{exactrotation}
\end{equation}
The extreme values of the quadratic form on the unit sphere are the extreme eigenvalues. Since the factor ranges from zero to $\kappa$, the smallest and largest products are $\kappa l$ and $\kappa v$. All intermediate values are attained by continuity. The allowed additive errors can be chosen independently of the rotation. Their projection is the interval $[-H(w),H(w)]$ by~\eqref{H}. Adding the intervals and reversing signs when solving for the true mean yields~\eqref{sharp}. Each endpoint of the error range is attained by an admissible rotation and a supporting error vector.
\end{proof}

The midpoint and half-width of~\eqref{sharp} are
\begin{align}
 m_\theta&=\tilde\mu-\tfrac12\kappa(v+l),\\
 h_\theta&=H(w)+\tfrac12\kappa(v-l).
 \label{centred}
\end{align}
If the readout centre must remain unchanged, the half-width is instead $H(w)+\kappa\max(v,-l)$. For a semidefinite $J$, allowing a change of centre halves the rotation contribution. This does not halve the entire uncertainty, since $H(w)$ remains.

A useful geometric example is a sphere centred at the origin. All $p_i$ are parallel to $n_i$ and the first-order rotation columns vanish. For radius $L$ the finite contribution of a single point is $-L(1-\cos\phi)(1-(a^\top n_i)^2)$. A finite rotation thus produces nonzero projected displacements of nominally corresponding points even though the sphere as a set is unchanged. A closest-surface evaluation with rematching could instead return zero. This is a concrete reason to specify the correspondence convention when interpreting~\eqref{sharp}.

\subsection{What is sharp and what remains conservative}
The design in the experiments uses $w_*$ from the linear problem for every candidate. It then ranks candidates by~\eqref{centred}. The result is optimal among those candidate readouts under the stated score. The proof does not establish optimality among all nonlinear estimators of pose and shape. In particular, rotation may be further restricted by the observed reference data. A fixed allowance deliberately gives up that information.

It is possible to optimize the weights as well. For a fixed set of groups, $J(w)$ is affine in $w$. The maximum eigenvalue is convex as a supremum of affine functions. The negative minimum eigenvalue has the same property. Consequently the objective in~\eqref{centred} is convex under~\eqref{balance}. Introducing $t_+,t_-\ge0$ yields the equivalent formulation
\begin{align}
 \min_{w,t_+,t_-}\quad & H(w)+\kappa(t_++t_-)/2\\
 \text{subject to}\quad & A_D^\top w=a,\nonumber\\
 &-t_- I_3\preceq J(w)\preceq t_+I_3 .\nonumber
\end{align}
Here $a$ denotes the target pose vector of~\eqref{balance}. The order $\preceq$ is the positive semidefinite order. For nonzero $u$ and $s>0$, the norm in $H$ contains a fixed nonzero block and an injective linear block in $w$. It is strictly convex in $w$. A feasible instance therefore has a unique optimal weight vector. We give this formulation to distinguish continuous weight optimization from the finite subset search tested below.

\subsection{Reference frame and coordinate scaling}
Changing the conditioning length $\ell$ rescales the rotation columns and the corresponding pose coordinates inversely. The equality constraints on the weights are unchanged, as are the optimum and its half-width. A change of origin by a vector $o$ adds a term proportional to $o\times n_i$ to the rotational rows. This term cancels in~\eqref{balance} by the translation equations. The change in the signed matrix $T$ also vanishes because $\sum_i\alpha_i n_i=0$.

These observations give two implementation checks. Changing millimetres to another length unit must change all length-valued inputs, including $s$ and the scale of the error modes, by the same factor. Moving the origin while keeping normals and physical correspondences fixed should leave the sharp rotation score unchanged. The triangle bound in~\eqref{rot} depends on distances to the chosen origin and need not share that invariance.

\section{Numerical evaluation}
\subsection{Stable solution and diagnostic checks}
The expressions in terms of $M$ are convenient for subset enumeration because the contribution of each region can be computed once. An independent implementation can work directly with the augmented least-squares system
\begin{equation}
 L=\begin{bmatrix}X_D/s\\0\quad I\end{bmatrix},
 \qquad b_L=\begin{bmatrix}y_D/s\\0\end{bmatrix}.
\end{equation}
The bottom rows select the shared-mode coefficients. With a thin QR factorization $L=QR$, the least-squares minimizer satisfies $R\hat z=Q^\top b_L$ and $g^\top M^{-1}g=\norm{R^{-\top}g}^2$. The latter relation requires one triangular solve. There is no need to form a matrix inverse.

The main reason to prefer the augmented formulation on delicate geometries is the squaring of the spectral condition number in $M=L^\top L$~\cite{bjorck}. A small residual in the normal equations can coexist with a poorly determined prediction. Pivoted QR or a singular value decomposition of $L$ also provides a basis in which to examine the projection of $g$ onto weak directions. Small singular values should not simply be set to zero and forgotten. A target component along a discarded direction requires either an external bound on that component or an explicit declaration of non-identifiability.

For a full-rank design, three inexpensive quantities are useful for checking a computed readout:
\begin{align}
 \epsilon_1 &= \norm{A_D^\top w_*-a}_\infty,\\
 \epsilon_2 &= |H(w_*)^2-h_D^2|,\\
 \epsilon_3 &= \norm{M\hat z-X_D^\top y_D/s^2}_\infty .
\end{align}
The first tests cancellation of the physical pose. The second compares the image of the uncertainty set to the information-matrix calculation. The third tests the fit of the linear system. The scales of these checks differ. A test of cancellation alone cannot detect a wrong mode amplitude used consistently throughout the calculation.

\subsection{Evaluating a fixed set of sites}
The nominal sample points, normals, mode matrix and grouping can be prepared before the scan arrives. For a fixed design with no group faults, the measured value requires two inner products once $w_*$ is known. Computing the conditional half-width requires the fitted residual as well. The latter can be evaluated as
\begin{equation}
 r=\norm{L\hat z-b_L}^2,
\end{equation}
which avoids subtracting two large nearly equal squared norms. If $r$ appears above unity by more than the numerical precision justified for the solve, the implementation should mark the model infeasible. Clipping a materially negative value of $1-r$ to zero and reporting a zero-width interval would give the strongest possible assurance precisely when the assumptions fail.

For the single-fault case, one can prepare a factorization for each omitted group. For multiple candidate part measurements at the same sites, the right-hand sides can be stacked as columns. This is how the implementation processes all five possible locations of a synthetic offset. Fits for distinct records share the same nominal geometry but do not share their error budgets.

\subsection{Complexity and verification}
For $k$ selected groups and $q$ hidden faults, the conditional calculation needs at most $\binom{k}{q}$ maximal omissions. The uniform planning calculation uses $\binom{k}{2q}$ retained-set scores when $2q\le k$. Indexing the subsets once also permits reuse across all larger designs. In the five-group experiment, for example, 2,002 candidates each require ten three-region scores. Only 364 distinct triples exist. Their reuse reduces 20,020 requests per task to 364 distinct solves and table lookups.

The number of possible groups will be much greater on a densely tessellated surface. One option is to group nearby samples using the expected field of view and visibility before evaluation. The resulting object is a design over physically executable scans. The optimality claims would then apply to those groups only. Restricting the candidates after observing a particularly favourable measurement would require a revised assessment of the measurement procedure.

\section{Computational experiment}
\subsection{Geometry and protocol}
All test surfaces are analytic and comparable in size to small printed models. No patient data, segmented anatomy, physical parts or scanner measurements enter the experiment. For a unit direction $v=(x,y,z)$ define $p(v)=\mathrm{diag}(a)\rho(v)v$. The three choices of $a$ in millimetres were $(46,34,60)$, $(50,46,54)$ and $(46,34,60)$. For the first two shapes $\rho=1$. The third shape keeps the semi-axes of the first and modulates its radius by $\rho=1+0.23xz+0.15y^3$. Normals were computed by normalizing
\[
 \mathrm{diag}(a)^{-1}\left[\rho v-(I-vv^\top)\nabla\rho\right].
\]
We set $\ell=50$ mm, $s=0.12$ mm and used the following row of $B$ with $\beta=0.06$ mm:
\[
 \beta\left(1,\,2xy,\,2xz,\,2yz,\,x^2-y^2,\,(3z^2-1)/2\right).
\]
The modes represent hypothetical coherent measurement errors. The scales are design inputs chosen for sensitivity analysis. No calibration is implied.

A Fibonacci grid of size $N$ has heights $z_i=1-2(i+1/2)/N$ and azimuths $\pi(3-\sqrt5)(i+1/2)$, $0\leq i<N$. Twelve grid directions served as patch axes. Each patch had 48 samples in a cap of half-angle $12^\circ$, $25^\circ$ or $40^\circ$. For each axis the four closest directions of an 18-direction grid were excluded. The remaining fourteen, ordered by increasing dot product with the axis, were candidate reference centres. Each contributed eight samples in a $5^\circ$ cap. The smallest centre-to-axis separation was $53.06^\circ$. Cap sampling rescales grid heights to $[\cos\alpha,1]$ while retaining azimuth in a local frame whose first axis is the normalized cross product of the cap axis with the global vertical. All caps are defined on the parameter sphere.

The design comprises $3\times12\times3=108$ tasks. For each task we scored all $\binom{14}{3}=364$ triples, giving 39,312 task--triple combinations. The comparison criteria were as follows.
\begin{itemize}
\item \textit{Target} minimizes $h_D$. \textit{Pose volume} maximizes $\log\det M-\log\det M_{cc}$, the log determinant of the pose information after eliminating the error modes by a Schur complement.
\item \textit{No modes in design} minimizes the target criterion with $\beta=0$, then evaluates the selected triple at the common $\beta=0.06$ mm. We separately retain its nominal prediction at zero mode strength.
\item \textit{Forward} starts from the best single region and adds two regions. \textit{Exchange} then accepts the best swap until no reduction exceeds $10^{-10}$ mm. All sampled single-region initializations were numerically solvable.
\item The within-task median over triples describes unoptimized selection. Using all fourteen regions gives a separate higher-cost reference.
\end{itemize}
All comparisons use the same worst-case half-width definition and budget unless explicitly varied. The code checks cancellation of all six linear pose components and independently evaluates the norm of the error functional for each optimal triple. It also constructs both extremal solutions of Proposition~\ref{mainprop} at a nonzero reference residual and checks their energy and displacement to absolute tolerance $10^{-7}$.

\begin{figure*}[t]
\centering
\begin{tikzpicture}[font=\footnotesize,x=1cm,y=1cm]
\begin{scope}[x=.00685cm,y=3.8cm]
\node[font=\small\bfseries] at (475,1.115) {A\quad Design comparison};
\foreach \i in {0,200,400,600,800}{\draw[gray!25] (\i,1)--(\i,0) node[below,black]{\i};}
\foreach \i in {0,0.25,0.5,0.75,1}{\draw[gray!25] (950,\i)--(0,\i) node[left,black]{\i};}
\draw (0,1)--(0,0)--(950,0);
\node at (475,-.23) {Worst-case half-width ($\mu$m)};
\node[rotate=90] at (-160,.5) {Fraction of tasks};
\draw[gray,dotted,line width=.85pt] (0,0) -| (60.628,0.00000) -| (63.820,0.00926) -| (67.736,0.01852) -| (68.100,0.02778) -| (70.531,0.03704) -| (70.749,0.04630) -| (71.162,0.05556) -| (71.485,0.06481) -| (71.816,0.07407) -| (71.984,0.08333) -| (72.223,0.09259) -| (73.184,0.10185) -| (73.184,0.11111) -| (73.697,0.12037) -| (74.230,0.12963) -| (74.354,0.13889) -| (75.262,0.14815) -| (76.791,0.15741) -| (76.914,0.16667) -| (77.740,0.17593) -| (77.911,0.18519) -| (78.044,0.19444) -| (78.497,0.20370) -| (79.184,0.21296) -| (79.289,0.22222) -| (79.636,0.23148) -| (79.649,0.24074) -| (79.889,0.25000) -| (80.000,0.25926) -| (81.318,0.26852) -| (81.500,0.27778) -| (81.643,0.28704) -| (82.061,0.29630) -| (82.104,0.30556) -| (82.650,0.31481) -| (83.074,0.32407) -| (83.116,0.33333) -| (83.388,0.34259) -| (83.583,0.35185) -| (83.596,0.36111) -| (84.001,0.37037) -| (84.464,0.37963) -| (84.626,0.38889) -| (85.450,0.39815) -| (85.818,0.40741) -| (85.918,0.41667) -| (86.018,0.42593) -| (86.688,0.43519) -| (87.506,0.44444) -| (87.861,0.45370) -| (87.907,0.46296) -| (88.405,0.47222) -| (89.106,0.48148) -| (89.354,0.49074) -| (89.755,0.50000) -| (90.100,0.50926) -| (90.618,0.51852) -| (91.038,0.52778) -| (91.168,0.53704) -| (91.751,0.54630) -| (91.790,0.55556) -| (92.030,0.56481) -| (92.065,0.57407) -| (92.906,0.58333) -| (93.155,0.59259) -| (93.374,0.60185) -| (93.574,0.61111) -| (93.900,0.62037) -| (94.681,0.62963) -| (94.797,0.63889) -| (95.341,0.64815) -| (95.868,0.65741) -| (96.020,0.66667) -| (96.030,0.67593) -| (97.247,0.68519) -| (97.542,0.69444) -| (98.489,0.70370) -| (98.777,0.71296) -| (99.575,0.72222) -| (99.763,0.73148) -| (100.807,0.74074) -| (101.152,0.75000) -| (101.765,0.75926) -| (102.121,0.76852) -| (102.153,0.77778) -| (102.320,0.78704) -| (103.819,0.79630) -| (104.087,0.80556) -| (104.427,0.81481) -| (105.625,0.82407) -| (105.625,0.83333) -| (106.423,0.84259) -| (106.493,0.85185) -| (107.002,0.86111) -| (108.837,0.87037) -| (110.602,0.87963) -| (111.171,0.88889) -| (112.519,0.89815) -| (112.819,0.90741) -| (113.056,0.91667) -| (113.226,0.92593) -| (114.314,0.93519) -| (119.157,0.94444) -| (119.843,0.95370) -| (120.576,0.96296) -| (121.268,0.97222) -| (130.515,0.98148) -| (131.024,0.99074) -- (131.024,1);
\draw[gray,dotted,line width=.85pt] (505,0.57)--(607,0.57) node[right,black] {All fourteen};
\draw[target,solid,line width=.85pt] (0,0) -| (147.150,0.00000) -| (154.191,0.00926) -| (157.688,0.01852) -| (157.994,0.02778) -| (158.436,0.03704) -| (161.262,0.04630) -| (162.242,0.05556) -| (165.709,0.06481) -| (166.179,0.07407) -| (168.105,0.08333) -| (169.077,0.09259) -| (172.205,0.10185) -| (173.652,0.11111) -| (175.685,0.12037) -| (175.974,0.12963) -| (177.731,0.13889) -| (182.893,0.14815) -| (184.397,0.15741) -| (184.800,0.16667) -| (186.156,0.17593) -| (187.349,0.18519) -| (187.561,0.19444) -| (192.003,0.20370) -| (192.226,0.21296) -| (199.603,0.22222) -| (200.751,0.23148) -| (201.492,0.24074) -| (202.775,0.25000) -| (203.836,0.25926) -| (204.598,0.26852) -| (206.403,0.27778) -| (207.074,0.28704) -| (207.971,0.29630) -| (209.277,0.30556) -| (210.499,0.31481) -| (212.103,0.32407) -| (212.708,0.33333) -| (214.387,0.34259) -| (215.577,0.35185) -| (216.946,0.36111) -| (217.530,0.37037) -| (218.923,0.37963) -| (220.882,0.38889) -| (221.505,0.39815) -| (223.320,0.40741) -| (225.321,0.41667) -| (227.364,0.42593) -| (228.882,0.43519) -| (228.972,0.44444) -| (229.142,0.45370) -| (230.427,0.46296) -| (230.953,0.47222) -| (234.455,0.48148) -| (234.690,0.49074) -| (234.812,0.50000) -| (236.803,0.50926) -| (237.500,0.51852) -| (238.783,0.52778) -| (238.814,0.53704) -| (240.829,0.54630) -| (242.661,0.55556) -| (244.199,0.56481) -| (245.616,0.57407) -| (245.901,0.58333) -| (248.967,0.59259) -| (250.868,0.60185) -| (252.763,0.61111) -| (256.503,0.62037) -| (256.865,0.62963) -| (257.201,0.63889) -| (257.479,0.64815) -| (257.770,0.65741) -| (259.836,0.66667) -| (261.454,0.67593) -| (262.140,0.68519) -| (266.697,0.69444) -| (268.110,0.70370) -| (270.855,0.71296) -| (272.135,0.72222) -| (274.715,0.73148) -| (276.943,0.74074) -| (277.102,0.75000) -| (278.350,0.75926) -| (279.203,0.76852) -| (281.640,0.77778) -| (286.534,0.78704) -| (287.344,0.79630) -| (291.514,0.80556) -| (297.569,0.81481) -| (298.700,0.82407) -| (299.562,0.83333) -| (302.602,0.84259) -| (308.247,0.85185) -| (310.634,0.86111) -| (319.192,0.87037) -| (320.480,0.87963) -| (323.435,0.88889) -| (329.915,0.89815) -| (333.671,0.90741) -| (340.232,0.91667) -| (340.922,0.92593) -| (341.385,0.93519) -| (346.423,0.94444) -| (352.934,0.95370) -| (365.597,0.96296) -| (369.868,0.97222) -| (372.114,0.98148) -| (387.126,0.99074) -- (387.126,1);
\draw[target,solid,line width=.85pt] (505,0.48)--(607,0.48) node[right,black] {Target};
\draw[swap,dotted,line width=.85pt] (0,0) -| (147.150,0.00000) -| (154.191,0.00926) -| (157.688,0.01852) -| (157.994,0.02778) -| (160.811,0.03704) -| (161.262,0.04630) -| (165.709,0.05556) -| (168.105,0.06481) -| (169.077,0.07407) -| (172.718,0.08333) -| (173.652,0.09259) -| (175.685,0.10185) -| (175.974,0.11111) -| (182.893,0.12037) -| (184.397,0.12963) -| (184.800,0.13889) -| (186.156,0.14815) -| (188.265,0.15741) -| (192.003,0.16667) -| (192.226,0.17593) -| (199.318,0.18519) -| (199.603,0.19444) -| (200.751,0.20370) -| (201.492,0.21296) -| (202.233,0.22222) -| (202.775,0.23148) -| (204.598,0.24074) -| (206.970,0.25000) -| (207.074,0.25926) -| (207.971,0.26852) -| (210.499,0.27778) -| (212.103,0.28704) -| (214.387,0.29630) -| (215.577,0.30556) -| (216.946,0.31481) -| (217.530,0.32407) -| (218.923,0.33333) -| (220.882,0.34259) -| (221.505,0.35185) -| (223.516,0.36111) -| (224.730,0.37037) -| (225.321,0.37963) -| (228.882,0.38889) -| (228.972,0.39815) -| (230.427,0.40741) -| (234.455,0.41667) -| (234.812,0.42593) -| (235.861,0.43519) -| (237.500,0.44444) -| (238.145,0.45370) -| (238.783,0.46296) -| (238.814,0.47222) -| (240.829,0.48148) -| (242.661,0.49074) -| (243.143,0.50000) -| (244.199,0.50926) -| (244.496,0.51852) -| (245.616,0.52778) -| (250.868,0.53704) -| (252.509,0.54630) -| (255.246,0.55556) -| (255.804,0.56481) -| (256.503,0.57407) -| (257.201,0.58333) -| (257.479,0.59259) -| (257.770,0.60185) -| (259.098,0.61111) -| (260.231,0.62037) -| (261.454,0.62963) -| (262.140,0.63889) -| (266.697,0.64815) -| (270.304,0.65741) -| (270.855,0.66667) -| (272.135,0.67593) -| (274.701,0.68519) -| (274.715,0.69444) -| (276.943,0.70370) -| (277.102,0.71296) -| (278.350,0.72222) -| (294.126,0.73148) -| (294.467,0.74074) -| (295.084,0.75000) -| (297.569,0.75926) -| (299.562,0.76852) -| (308.247,0.77778) -| (311.324,0.78704) -| (319.799,0.79630) -| (323.435,0.80556) -| (323.474,0.81481) -| (329.328,0.82407) -| (329.417,0.83333) -| (344.719,0.84259) -| (346.423,0.85185) -| (352.934,0.86111) -| (355.597,0.87037) -| (361.936,0.87963) -| (367.671,0.88889) -| (372.114,0.89815) -| (387.126,0.90741) -| (389.515,0.91667) -| (410.148,0.92593) -| (423.166,0.93519) -| (426.330,0.94444) -| (434.878,0.95370) -| (458.039,0.96296) -| (492.041,0.97222) -| (603.020,0.98148) -| (665.291,0.99074) -- (665.291,1);
\draw[swap,dotted,line width=.85pt] (505,0.38999999999999996)--(607,0.38999999999999996) node[right,black] {Exchange};
\draw[forward,dashed,line width=.85pt] (0,0) -| (223.427,0.00000) -| (224.730,0.00926) -| (230.328,0.01852) -| (232.292,0.02778) -| (233.033,0.03704) -| (235.861,0.04630) -| (235.998,0.05556) -| (239.464,0.06481) -| (247.516,0.07407) -| (247.577,0.08333) -| (256.503,0.09259) -| (257.201,0.10185) -| (257.316,0.11111) -| (259.398,0.12037) -| (265.039,0.12963) -| (270.309,0.13889) -| (275.500,0.14815) -| (275.540,0.15741) -| (278.614,0.16667) -| (283.500,0.17593) -| (293.817,0.18519) -| (294.537,0.19444) -| (301.549,0.20370) -| (304.765,0.21296) -| (305.223,0.22222) -| (310.528,0.23148) -| (312.383,0.24074) -| (312.768,0.25000) -| (313.111,0.25926) -| (315.261,0.26852) -| (321.783,0.27778) -| (322.192,0.28704) -| (325.733,0.29630) -| (329.682,0.30556) -| (332.234,0.31481) -| (341.739,0.32407) -| (349.788,0.33333) -| (354.652,0.34259) -| (355.541,0.35185) -| (357.008,0.36111) -| (361.017,0.37037) -| (361.936,0.37963) -| (362.326,0.38889) -| (363.174,0.39815) -| (365.988,0.40741) -| (366.623,0.41667) -| (367.991,0.42593) -| (368.337,0.43519) -| (369.699,0.44444) -| (370.309,0.45370) -| (371.646,0.46296) -| (372.985,0.47222) -| (375.514,0.48148) -| (377.069,0.49074) -| (384.685,0.50000) -| (387.108,0.50926) -| (388.179,0.51852) -| (388.852,0.52778) -| (388.915,0.53704) -| (390.810,0.54630) -| (392.399,0.55556) -| (392.670,0.56481) -| (394.106,0.57407) -| (395.703,0.58333) -| (397.309,0.59259) -| (398.466,0.60185) -| (402.876,0.61111) -| (416.280,0.62037) -| (419.440,0.62963) -| (424.316,0.63889) -| (424.895,0.64815) -| (426.330,0.65741) -| (432.418,0.66667) -| (434.262,0.67593) -| (434.805,0.68519) -| (436.195,0.69444) -| (440.878,0.70370) -| (442.692,0.71296) -| (443.634,0.72222) -| (445.829,0.73148) -| (450.334,0.74074) -| (450.730,0.75000) -| (453.076,0.75926) -| (455.505,0.76852) -| (456.158,0.77778) -| (457.334,0.78704) -| (467.406,0.79630) -| (472.688,0.80556) -| (491.555,0.81481) -| (492.937,0.82407) -| (500.019,0.83333) -| (502.729,0.84259) -| (509.889,0.85185) -| (515.060,0.86111) -| (519.564,0.87037) -| (524.378,0.87963) -| (530.609,0.88889) -| (550.167,0.89815) -| (564.745,0.90741) -| (577.294,0.91667) -| (596.316,0.92593) -| (598.140,0.93519) -| (603.020,0.94444) -| (607.505,0.95370) -| (616.681,0.96296) -| (626.565,0.97222) -| (648.580,0.98148) -| (665.291,0.99074) -- (665.291,1);
\draw[forward,dashed,line width=.85pt] (505,0.29999999999999993)--(607,0.29999999999999993) node[right,black] {Forward};
\draw[nomode,dash dot,line width=.85pt] (0,0) -| (157.688,0.00000) -| (157.994,0.00926) -| (160.811,0.01852) -| (161.064,0.02778) -| (161.262,0.03704) -| (166.179,0.04630) -| (173.652,0.05556) -| (175.974,0.06481) -| (176.317,0.07407) -| (177.731,0.08333) -| (180.025,0.09259) -| (182.893,0.10185) -| (184.397,0.11111) -| (184.800,0.12037) -| (185.746,0.12963) -| (187.349,0.13889) -| (190.817,0.14815) -| (192.226,0.15741) -| (200.751,0.16667) -| (202.775,0.17593) -| (204.598,0.18519) -| (206.403,0.19444) -| (207.127,0.20370) -| (207.971,0.21296) -| (210.756,0.22222) -| (212.103,0.23148) -| (212.459,0.24074) -| (212.708,0.25000) -| (212.760,0.25926) -| (212.908,0.26852) -| (214.387,0.27778) -| (214.638,0.28704) -| (215.577,0.29630) -| (217.444,0.30556) -| (217.774,0.31481) -| (218.923,0.32407) -| (220.882,0.33333) -| (221.505,0.34259) -| (221.655,0.35185) -| (227.067,0.36111) -| (227.307,0.37037) -| (228.882,0.37963) -| (228.972,0.38889) -| (233.442,0.39815) -| (233.860,0.40741) -| (234.690,0.41667) -| (234.812,0.42593) -| (236.803,0.43519) -| (238.783,0.44444) -| (238.814,0.45370) -| (240.829,0.46296) -| (241.966,0.47222) -| (242.661,0.48148) -| (243.143,0.49074) -| (244.199,0.50000) -| (245.616,0.50926) -| (245.901,0.51852) -| (248.141,0.52778) -| (248.967,0.53704) -| (250.868,0.54630) -| (256.503,0.55556) -| (256.865,0.56481) -| (257.201,0.57407) -| (257.205,0.58333) -| (257.479,0.59259) -| (257.770,0.60185) -| (260.308,0.61111) -| (261.454,0.62037) -| (263.347,0.62963) -| (266.697,0.63889) -| (274.148,0.64815) -| (274.715,0.65741) -| (276.943,0.66667) -| (277.102,0.67593) -| (278.350,0.68519) -| (280.149,0.69444) -| (284.919,0.70370) -| (286.534,0.71296) -| (289.836,0.72222) -| (291.514,0.73148) -| (293.161,0.74074) -| (294.467,0.75000) -| (297.227,0.75926) -| (297.569,0.76852) -| (298.700,0.77778) -| (299.562,0.78704) -| (299.869,0.79630) -| (302.602,0.80556) -| (308.162,0.81481) -| (310.634,0.82407) -| (314.640,0.83333) -| (320.480,0.84259) -| (321.059,0.85185) -| (323.435,0.86111) -| (328.392,0.87037) -| (329.328,0.87963) -| (329.915,0.88889) -| (333.671,0.89815) -| (339.403,0.90741) -| (340.232,0.91667) -| (340.922,0.92593) -| (346.423,0.93519) -| (348.250,0.94444) -| (352.934,0.95370) -| (365.597,0.96296) -| (369.868,0.97222) -| (372.114,0.98148) -| (387.126,0.99074) -- (387.126,1);
\draw[nomode,dash dot,line width=.85pt] (505,0.20999999999999996)--(607,0.20999999999999996) node[right,black] {No modes in design};
\draw[pose,solid,line width=.85pt] (0,0) -| (195.318,0.00000) -| (220.365,0.00926) -| (233.845,0.01852) -| (234.603,0.02778) -| (277.914,0.03704) -| (284.016,0.04630) -| (296.337,0.05556) -| (296.467,0.06481) -| (296.963,0.07407) -| (309.837,0.08333) -| (316.235,0.09259) -| (319.927,0.10185) -| (321.405,0.11111) -| (328.291,0.12037) -| (332.770,0.12963) -| (332.799,0.13889) -| (335.841,0.14815) -| (338.105,0.15741) -| (339.421,0.16667) -| (346.712,0.17593) -| (346.996,0.18519) -| (347.984,0.19444) -| (350.180,0.20370) -| (355.832,0.21296) -| (360.507,0.22222) -| (361.622,0.23148) -| (361.713,0.24074) -| (361.858,0.25000) -| (362.504,0.25926) -| (369.952,0.26852) -| (373.390,0.27778) -| (375.085,0.28704) -| (376.726,0.29630) -| (381.893,0.30556) -| (385.574,0.31481) -| (385.582,0.32407) -| (394.593,0.33333) -| (394.612,0.34259) -| (395.793,0.35185) -| (398.753,0.36111) -| (399.443,0.37037) -| (409.349,0.37963) -| (412.573,0.38889) -| (413.594,0.39815) -| (416.597,0.40741) -| (419.440,0.41667) -| (420.714,0.42593) -| (421.429,0.43519) -| (424.125,0.44444) -| (426.717,0.45370) -| (429.821,0.46296) -| (430.096,0.47222) -| (431.742,0.48148) -| (437.527,0.49074) -| (439.430,0.50000) -| (440.810,0.50926) -| (445.886,0.51852) -| (451.989,0.52778) -| (452.403,0.53704) -| (452.494,0.54630) -| (460.367,0.55556) -| (474.757,0.56481) -| (474.818,0.57407) -| (479.592,0.58333) -| (483.050,0.59259) -| (483.331,0.60185) -| (485.409,0.61111) -| (485.421,0.62037) -| (489.532,0.62963) -| (495.557,0.63889) -| (497.835,0.64815) -| (505.992,0.65741) -| (512.563,0.66667) -| (514.914,0.67593) -| (515.012,0.68519) -| (520.848,0.69444) -| (522.242,0.70370) -| (527.381,0.71296) -| (528.011,0.72222) -| (529.854,0.73148) -| (530.432,0.74074) -| (530.559,0.75000) -| (533.475,0.75926) -| (535.966,0.76852) -| (539.685,0.77778) -| (544.746,0.78704) -| (548.268,0.79630) -| (557.360,0.80556) -| (563.691,0.81481) -| (570.026,0.82407) -| (577.231,0.83333) -| (600.563,0.84259) -| (613.373,0.85185) -| (619.610,0.86111) -| (620.735,0.87037) -| (621.059,0.87963) -| (621.961,0.88889) -| (622.204,0.89815) -| (634.006,0.90741) -| (651.313,0.91667) -| (655.766,0.92593) -| (668.795,0.93519) -| (672.406,0.94444) -| (673.218,0.95370) -| (686.909,0.96296) -| (735.456,0.97222) -| (855.745,0.98148) -| (920.527,0.99074) -- (920.527,1);
\draw[pose,solid,line width=.85pt] (505,0.12)--(607,0.12) node[right,black] {Pose volume};
\end{scope}
\begin{scope}[shift={(8.65,0)},x=.00685cm,y=.004cm]
\node[font=\small\bfseries] at (475,1060) {B\quad Paired half-widths};
\foreach \i in {0,200,400,600,800}{
\draw[gray!25] (\i,950)--(\i,0) node[below,black]{\i};
\draw[gray!25] (950,\i)--(0,\i) node[left,black]{\i};}
\draw (0,950)--(0,0)--(950,0);
\draw[densely dotted,gray] (0,0)--(950,950);
\node at (475,-219) {Target design ($\mu$m)};
\node[rotate=90] at (-155,475) {Pose-volume design ($\mu$m)};
\fill[target,opacity=.8] (299.5624,385.5821) circle[radius=1.5pt];
\fill[target,opacity=.8] (278.3497,360.5072) circle[radius=1.5pt];
\fill[target,opacity=.8] (244.1991,319.9274) circle[radius=1.5pt];
\fill[target,opacity=.8] (340.9223,686.9086) circle[radius=1.5pt];
\fill[target,opacity=.8] (323.4350,622.2040) circle[radius=1.5pt];
\fill[target,opacity=.8] (297.5690,512.5628) circle[radius=1.5pt];
\fill[target,opacity=.8] (266.6974,668.7945) circle[radius=1.5pt];
\fill[target,opacity=.8] (242.6614,619.6103) circle[radius=1.5pt];
\fill[target,opacity=.8] (204.5977,533.4750) circle[radius=1.5pt];
\fill[target,opacity=.8] (256.8649,514.9140) circle[radius=1.5pt];
\fill[target,opacity=.8] (245.9015,483.0503) circle[radius=1.5pt];
\fill[target,opacity=.8] (225.3206,421.4293) circle[radius=1.5pt];
\fill[target,opacity=.8] (157.6877,563.6907) circle[radius=1.5pt];
\fill[target,opacity=.8] (154.1906,548.2676) circle[radius=1.5pt];
\fill[target,opacity=.8] (147.1499,515.0116) circle[radius=1.5pt];
\fill[target,opacity=.8] (230.9534,505.9920) circle[radius=1.5pt];
\fill[target,opacity=.8] (227.3639,479.5924) circle[radius=1.5pt];
\fill[target,opacity=.8] (209.2768,430.0955) circle[radius=1.5pt];
\fill[target,opacity=.8] (182.8928,234.6029) circle[radius=1.5pt];
\fill[target,opacity=.8] (173.6524,220.3645) circle[radius=1.5pt];
\fill[target,opacity=.8] (157.9940,195.3181) circle[radius=1.5pt];
\fill[target,opacity=.8] (268.1096,424.1248) circle[radius=1.5pt];
\fill[target,opacity=.8] (252.7625,394.6124) circle[radius=1.5pt];
\fill[target,opacity=.8] (229.1421,338.1051) circle[radius=1.5pt];
\fill[target,opacity=.8] (221.5051,485.4213) circle[radius=1.5pt];
\fill[target,opacity=.8] (218.9232,474.7568) circle[radius=1.5pt];
\fill[target,opacity=.8] (207.0745,452.4034) circle[radius=1.5pt];
\fill[target,opacity=.8] (365.5966,651.3132) circle[radius=1.5pt];
\fill[target,opacity=.8] (352.9338,613.3727) circle[radius=1.5pt];
\fill[target,opacity=.8] (329.9155,539.6851) circle[radius=1.5pt];
\fill[target,opacity=.8] (310.6340,570.0259) circle[radius=1.5pt];
\fill[target,opacity=.8] (291.5140,520.8477) circle[radius=1.5pt];
\fill[target,opacity=.8] (257.2009,437.5273) circle[radius=1.5pt];
\fill[target,opacity=.8] (276.9432,309.8374) circle[radius=1.5pt];
\fill[target,opacity=.8] (250.8680,277.9143) circle[radius=1.5pt];
\fill[target,opacity=.8] (212.1030,233.8447) circle[radius=1.5pt];
\fill[target] (585,280) circle[radius=1.7pt] node[black,right] {Elongated};
\fill[nomode,opacity=.8] (274.7148,460.3675) circle[radius=1.5pt];
\fill[nomode,opacity=.8] (257.7699,431.7424) circle[radius=1.5pt];
\fill[nomode,opacity=.8] (228.8824,381.8935) circle[radius=1.5pt];
\fill[nomode,opacity=.8] (333.6709,474.8183) circle[radius=1.5pt];
\fill[nomode,opacity=.8] (320.4800,452.4942) circle[radius=1.5pt];
\fill[nomode,opacity=.8] (298.6999,412.5727) circle[radius=1.5pt];
\fill[nomode,opacity=.8] (261.4543,672.4064) circle[radius=1.5pt];
\fill[nomode,opacity=.8] (240.8294,621.9611) circle[radius=1.5pt];
\fill[nomode,opacity=.8] (206.4029,530.5586) circle[radius=1.5pt];
\fill[nomode,opacity=.8] (272.1349,529.8544) circle[radius=1.5pt];
\fill[nomode,opacity=.8] (259.8359,497.8355) circle[radius=1.5pt];
\fill[nomode,opacity=.8] (236.8028,439.4299) circle[radius=1.5pt];
\fill[nomode,opacity=.8] (169.0769,375.0846) circle[radius=1.5pt];
\fill[nomode,opacity=.8] (165.7090,362.5036) circle[radius=1.5pt];
\fill[nomode,opacity=.8] (158.4357,339.4210) circle[radius=1.5pt];
\fill[nomode,opacity=.8] (248.9666,577.2312) circle[radius=1.5pt];
\fill[nomode,opacity=.8] (234.6903,544.7456) circle[radius=1.5pt];
\fill[nomode,opacity=.8] (212.7076,485.4088) circle[radius=1.5pt];
\fill[nomode,opacity=.8] (184.3973,413.5943) circle[radius=1.5pt];
\fill[nomode,opacity=.8] (175.9740,395.7932) circle[radius=1.5pt];
\fill[nomode,opacity=.8] (161.2622,361.7132) circle[radius=1.5pt];
\fill[nomode,opacity=.8] (281.6403,522.2424) circle[radius=1.5pt];
\fill[nomode,opacity=.8] (262.1403,495.5571) circle[radius=1.5pt];
\fill[nomode,opacity=.8] (230.4269,445.8862) circle[radius=1.5pt];
\fill[nomode,opacity=.8] (245.6159,634.0056) circle[radius=1.5pt];
\fill[nomode,opacity=.8] (237.5000,600.5632) circle[radius=1.5pt];
\fill[nomode,opacity=.8] (210.4993,535.9663) circle[radius=1.5pt];
\fill[nomode,opacity=.8] (387.1260,920.5266) circle[radius=1.5pt];
\fill[nomode,opacity=.8] (372.1137,855.7453) circle[radius=1.5pt];
\fill[nomode,opacity=.8] (346.4226,735.4564) circle[radius=1.5pt];
\fill[nomode,opacity=.8] (302.6020,528.0106) circle[radius=1.5pt];
\fill[nomode,opacity=.8] (286.5343,489.5320) circle[radius=1.5pt];
\fill[nomode,opacity=.8] (256.5032,420.7139) circle[radius=1.5pt];
\fill[nomode,opacity=.8] (257.4792,655.7663) circle[radius=1.5pt];
\fill[nomode,opacity=.8] (238.8140,620.7350) circle[radius=1.5pt];
\fill[nomode,opacity=.8] (207.9711,557.3604) circle[radius=1.5pt];
\fill[nomode] (585,190) circle[radius=1.7pt] node[black,right] {Near-spherical};
\fill[pose,opacity=.8] (215.5769,440.8096) circle[radius=1.5pt];
\fill[pose,opacity=.8] (214.3869,394.5927) circle[radius=1.5pt];
\fill[pose,opacity=.8] (234.4547,316.2346) circle[radius=1.5pt];
\fill[pose,opacity=.8] (341.3851,419.4400) circle[radius=1.5pt];
\fill[pose,opacity=.8] (319.1916,398.7527) circle[radius=1.5pt];
\fill[pose,opacity=.8] (279.2026,361.8584) circle[radius=1.5pt];
\fill[pose,opacity=.8] (277.1017,530.4315) circle[radius=1.5pt];
\fill[pose,opacity=.8] (238.7831,483.3306) circle[radius=1.5pt];
\fill[pose,opacity=.8] (184.7997,409.3493) circle[radius=1.5pt];
\fill[pose,opacity=.8] (192.0034,376.7265) circle[radius=1.5pt];
\fill[pose,opacity=.8] (186.1565,361.6225) circle[radius=1.5pt];
\fill[pose,opacity=.8] (168.1053,332.7986) circle[radius=1.5pt];
\fill[pose,opacity=.8] (175.6846,385.5736) circle[radius=1.5pt];
\fill[pose,opacity=.8] (172.2051,373.3897) circle[radius=1.5pt];
\fill[pose,opacity=.8] (162.2422,346.7121) circle[radius=1.5pt];
\fill[pose,opacity=.8] (220.8815,350.1797) circle[radius=1.5pt];
\fill[pose,opacity=.8] (217.5295,332.7696) circle[radius=1.5pt];
\fill[pose,opacity=.8] (202.7751,296.9627) circle[radius=1.5pt];
\fill[pose,opacity=.8] (216.9460,451.9891) circle[radius=1.5pt];
\fill[pose,opacity=.8] (203.8363,416.5973) circle[radius=1.5pt];
\fill[pose,opacity=.8] (187.5611,355.8318) circle[radius=1.5pt];
\fill[pose,opacity=.8] (308.2470,673.2184) circle[radius=1.5pt];
\fill[pose,opacity=.8] (270.8555,621.0594) circle[radius=1.5pt];
\fill[pose,opacity=.8] (201.4924,527.3814) circle[radius=1.5pt];
\fill[pose,opacity=.8] (187.3488,346.9959) circle[radius=1.5pt];
\fill[pose,opacity=.8] (177.7310,328.2911) circle[radius=1.5pt];
\fill[pose,opacity=.8] (166.1787,296.3367) circle[radius=1.5pt];
\fill[pose,opacity=.8] (369.8676,426.7171) circle[radius=1.5pt];
\fill[pose,opacity=.8] (340.2321,399.4432) circle[radius=1.5pt];
\fill[pose,opacity=.8] (287.3443,347.9842) circle[radius=1.5pt];
\fill[pose,opacity=.8] (228.9724,335.8413) circle[radius=1.5pt];
\fill[pose,opacity=.8] (234.8122,321.4051) circle[radius=1.5pt];
\fill[pose,opacity=.8] (223.3196,296.4673) circle[radius=1.5pt];
\fill[pose,opacity=.8] (192.2260,429.8211) circle[radius=1.5pt];
\fill[pose,opacity=.8] (200.7511,369.9519) circle[radius=1.5pt];
\fill[pose,opacity=.8] (199.6033,284.0156) circle[radius=1.5pt];
\fill[pose] (585,100) circle[radius=1.7pt] node[black,right] {Modulated};
\end{scope}
\end{tikzpicture}
\caption{Distribution of design bounds and paired comparison. Each marker in B represents one task. The dotted diagonal denotes equal half-width. All fourteen regions require 112 reference samples, compared with 24 for each triple.}
\label{fig:comparison}
\end{figure*}
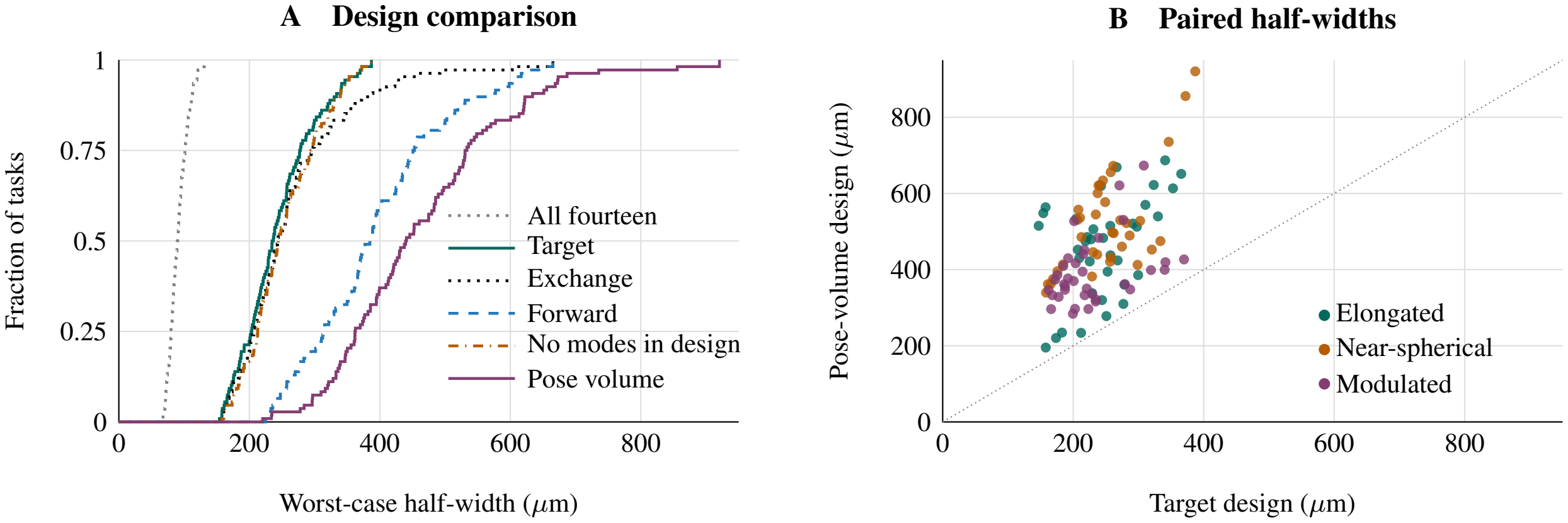
\section{Results}
\subsection{Precision under a three-region budget}
Table~\ref{tab:results} reports the distribution over the fixed task grid. A design threshold of 0.25 mm illustrates the resolution attainable before measurements are available. This threshold is not a product tolerance. The count is the number of tasks whose design has sufficient worst-case precision.

\begin{table}[tb]\footnotesize\setlength{\tabcolsep}{2.3pt}
\centering
\caption{Worst-case half-width $h_D$ in mm. Quartiles are across 108 tasks. The last column counts tasks with $h_D\leq0.25$ mm.}
\label{tab:results}
\begin{tabular}{@{}lrrrrr@{}}
\toprule
Design & Q1 & Median & Q3 & Max. & Count\\
\midrule
Target &0.202&0.235&0.277&0.387&65\\
Pose volume &0.362&0.438&0.530&0.921&4\\
No modes in design &0.213&0.244&0.293&0.387&59\\
Forward &0.313&0.381&0.450&0.665&10\\
Exchange &0.206&0.243&0.295&0.665&58\\
Median triple &0.611&0.748&0.868&1.163&0\\
\midrule
All fourteen &0.080&0.090&0.101&0.131&108\\
\bottomrule
\end{tabular}
\end{table}

The median paired ratio of pose-volume to target half-width was 1.92. The largest ratio was 3.57. Since exhaustive selection minimizes the evaluation criterion, the direction of this comparison is guaranteed. The size of each gap depends on the geometry. Target medians for the elongated, near-spherical and modulated shapes were 0.245, 0.247 and 0.215 mm, respectively. Corresponding pose-volume medians were 0.481, 0.497 and 0.372 mm.

Forward selection matched the optimum in only two tasks. One or more exchanges improved the number of matches to 68, with a median of one accepted swap and a maximum of four. The worst exchange result still had 1.99 times the optimal half-width. Designing without modes also matched the optimum in 68 tasks. Its own zero-mode calculation placed 107 tasks within 0.25 mm, but 48 of those failed that threshold when the selected design was evaluated with shared modes. The reduced model overstated precision.

For the elongated surface, axis index 4 and $12^\circ$ cap (Fig.~\ref{fig:example}), the target and pose-volume half-widths were 0.158 and 0.564 mm. At zero data, the two feasible intervals are centred on zero. With a hypothetical limit of $\pm0.25$ mm, only the first interval establishes conformity of the mean. Neither result determines the maximum pointwise deviation.

\subsection{How many reference regions are needed?}
The number of candidate regions determines the search cost. The number actually acquired determines the measurement effort. We varied the second number without changing the pool or the patch. For each task and cardinality $k$, we first summarized the scores across all subsets of that size. We then summarized those within-task statistics across the 108 geometries. This order prevents a cardinality with many candidate subsets from dominating the aggregate.

\begin{table}[tb]
\centering\small
\caption{Reference budget. Best and typical denote the median of the optimal and the median of the within-task median half-widths, in mm. Count uses the optimal design and a 0.25 mm planning threshold.}
\label{tab:budget}
\begin{tabular}{@{}rrrrrr@{}}
\toprule
$k$ & Points & Subsets & Best & Typical & Count\\\midrule
2 &16 &91 &0.486&2.545&2\\
3 &24 &364 &0.235&0.748&65\\
4 &32 &1001 &0.158&0.457&106\\
5 &40 &2002 &0.134&0.319&108\\
6 &48 &3003 &0.116&0.234&108\\
14&112&1&0.090&0.090&108\\
\bottomrule
\end{tabular}
\end{table}

The largest improvement in the median optimum occurred between two and three regions. Increasing the budget from three to four brought another 41 tasks below the planning threshold. Four regions still left two tasks slightly above it, with a maximum optimal half-width of 0.253 mm. Five sufficed for the entire grid under nominal conditions. This conclusion is specific to the prescribed geometry and degree of uncertainty.

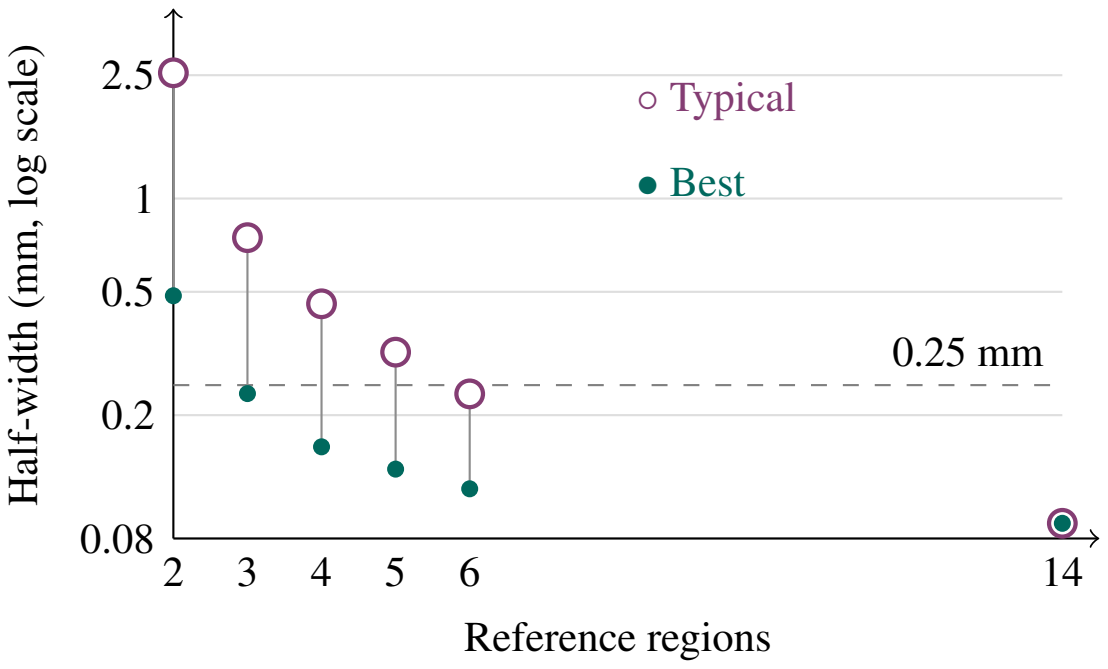
\begin{figure}[tb]
\centering
\begin{tikzpicture}[x=.49cm,y=2.05cm,font=\footnotesize]
\foreach \v/\t in {0/0.08,.39794/0.2,.79588/0.5,1.09691/1,1.49485/2.5}{
\draw[black!13] (2,\v)--(14,\v);
\node[left] at (2,\v) {\t};}
\draw[->] (2,0)--(14.5,0);
\draw[->] (2,0)--(2,1.71);
\foreach \x in {2,3,4,5,6,14}{\node[below] at (\x,0) {\x};}
\draw[gray,dashed] (2,.49485)--(14,.49485);
\node[above left] at (14,.49485) {0.25 mm};
\foreach \x/\a/\b in {2/.48565/2.54517,3/.23475/.74775,4/.1581/.45746,5/.13394/.31942,6/.11573/.23426,14/.08955/.08955}{
\draw[black!45] (\x,{ln(\a/.08)/ln(10)})--(\x,{ln(\b/.08)/ln(10)});
\draw[pose,thick,fill=white] (\x,{ln(\b/.08)/ln(10)}) circle (2.5pt);
\fill[target] (\x,{ln(\a/.08)/ln(10)}) circle (1.6pt);}
\node[below] at (8,-.21) {Reference regions};
\node[rotate=90] at (.03,.85) {Half-width (mm, log scale)};
\node[anchor=west,pose] at (8,1.41) {$\circ$ Typical};
\node[anchor=west,target] at (8,1.15) {$\bullet$ Best};
\end{tikzpicture}
\caption{Effect of selecting the subset at a fixed sample count. The vertical segment joins two summaries for the same budget. At fourteen regions the only available design is the complete set.}
\label{budgetfig}
\end{figure}

Figure~\ref{budgetfig} also shows a different way of using a fixed resource budget. The median optimal triple and the typical six-region design both have a half-width close to 0.235 mm. This is an aggregate comparison. The two designs need not perform similarly on a particular part. The result is evidence that choosing where to acquire references deserves attention before increasing the number of samples.

The value of extra observations depends on the aggregate bound. Here $s$ stays fixed when points are added. One interpretation is a set of possible errors for a hypothetical complete acquisition, restricted to whichever rows are collected. Every partial error vector satisfying the bound can be extended by zeros. With a fixed error scale per new observation the energy parameter could grow with the number of rows. The values in Table~\ref{tab:budget} must then be recomputed.

\subsection{Dependence on shared errors}
We next compared two actions under a change to the mode amplitude $\beta$. The first retained the three locations chosen at 0.06 mm and recomputed their weights. The second repeated the entire search at the new amplitude. In both cases the error bound was evaluated with the new amplitude. This differs from the earlier experiment in which a design assumed that no shared errors were present.

\begin{table}[tb]
\centering\small
\caption{Sensitivity to the shared mode scale. Half-widths and $\beta$ are in mm. Changed counts the tasks whose optimal triple differs from the reference selection at $\beta=0.06$.}
\label{tab:modes}
\begin{tabular}{@{}rrrrr@{}}
\toprule
$\beta$ & Fixed sites & Reselected & Changed & $\leq0.25$ mm\\
\midrule
0&0.153&0.136&40&107\\
0.015&0.157&0.146&38&104\\
0.030&0.177&0.168&28&99\\
0.060&0.235&0.235&0&65\\
0.120&0.385&0.336&72&7\\
0.240&0.671&0.457&104&0\\
\bottomrule
\end{tabular}
\end{table}

The gap between the two columns is modest near the original scale. At four times that scale it becomes large. The median bound after redesign is still above the planning limit. In this regime relocating the references cannot, by itself, meet the requested precision.

This pattern can be understood directly from Proposition~\ref{dual}. Write $B=\beta B_0$ and $\lambda=\beta^2$. For fixed $w$, the squared objective is affine and nondecreasing in $\lambda$. Minimizing over the feasible weights and all candidate triples gives the pointwise infimum of these affine functions. The resulting optimal squared bound is concave and nondecreasing in $\lambda$. Thus the possibility of switching designs can limit the growth of the bound but cannot reverse it. This statement holds task by task. It does not imply concavity of the median across tasks.

\subsection{Contribution of the measured patch to the fit}
To isolate attenuation, we changed the least-squares weight of each patch row relative to each reference row by a factor $\eta$. No change was made to the samples or to the input displacement. Let $F=A_D^\top A_D$ be positive definite and let $V=A_P F^{-1}A_P^\top$. Elimination of the reference pose in the weighted normal equations gives
\begin{equation}
 \gamma(\eta)=m^{-1}\mathbf1^\top(I_m+\eta V)^{-1}\mathbf1.
 \label{weighted}
\end{equation}
Indeed, if $q$ is the fitted pose and $r_P=\mathbf1-A_Pq$, then $Fq=\eta A_P^\top r_P$. Substitution gives $(I_m+\eta V)r_P=\mathbf1$. Each nonnegative eigenvalue $\lambda_i$ of $V$ contributes a multiple of $1/(1+\eta\lambda_i)$ to the retained fraction. Only the component in the null space of $V$ is unaffected by increasing the patch weight.

\begin{table}[tb]
\centering\small
\caption{Retained fraction of a unit patch displacement under a weighted rigid fit. The design is the nominal optimal triple in each task.}
\label{tab:leak}
\begin{tabular}{@{}rrrr@{}}
\toprule
Weight $\eta$ & Minimum & Median & Maximum\\\midrule
0.01&0.241&0.633&0.918\\
0.10&0.034&0.210&0.606\\
0.50&0.008&0.075&0.292\\
1.00&0.004&0.045&0.181\\
2.00&0.002&0.028&0.106\\
10.00&0.001&0.009&0.032\\
\bottomrule
\end{tabular}
\end{table}

A patch row weight of 0.01 still gave a median response of only 0.633. At zero patch weight, the references in this noise-free diagnostic force the pose to zero and the response is one. The sharp drop for small positive weights reflects directions that the reference geometry constrains weakly relative to the patch. It also explains why merely reducing a feature's influence in a registration objective is insufficient to guarantee recovery of its mean displacement.

\subsection{Attenuation and finite rotations}
When all 48 patch samples and the 24 selected reference samples entered an unweighted rigid fit, the median retained fraction $\gamma$ in~\eqref{gain} was 0.045. For cap angles of $12^\circ$, $25^\circ$ and $40^\circ$ the respective medians were 0.021, 0.045 and 0.073. The sampling deliberately gives the patch twice as many rows as the references, and the selected references optimize a held-out measurement. These fractions diagnose leakage in this particular layout. They are not estimates for a general ICP implementation.

To test the linear approximation we applied exact rotations about the origin around twelve Fibonacci axes to each task's nominal samples. We kept the original correspondences and nominal normals, with zero true defect, translation and measurement error. Each angle yielded 1,296 trials. Table~\ref{tab:stress} shows that a reference residual can pass the feasibility check even when the inferred interval misses the true value.
\begin{table}[tb]\footnotesize\setlength{\tabcolsep}{2.3pt}
\centering
\caption{Rotation stress test. Errors and inflation terms are in mm. Inflation is the median additional term in~\eqref{rot}. The median error is the median across tasks of the largest absolute midpoint error over twelve axes. A miss means that zero lies outside~\eqref{interval}.}
\label{tab:stress}
\begin{tabular}{@{}lrrrrr@{}}
\toprule
Angle & Median & Peak & Inflation & $r>1$ & Misses\\
\midrule
$0.5^\circ$&0.004&0.007&0.011&0&0\\
$2^\circ$&0.069&0.109&0.183&0&0\\
$5^\circ$&0.429&0.682&1.144&0&836\\
\bottomrule
\end{tabular}
\end{table}
The additional term in~\eqref{rot} bounded the rotation-only error in all trials. Its median at $5^\circ$ exceeds the median optimal linear half-width by almost a factor of five. Re-estimating the pose before inspection is therefore preferable in this setting. The absence of misses at smaller tested angles does not imply a universal angular threshold.

\subsection{Would an angular bound change the design?}
We rescored all triples using the entire right-hand side of~\eqref{rot} as the objective. This is a conservative design for an angle known only through an upper bound. At $0.5^\circ$, the selected triple changed in 3 of 108 tasks and the median bound stayed at 0.245 mm. At $2^\circ$, 17 selections changed and the median fell from 0.417 to 0.402 mm. At $5^\circ$, 39 selections changed and the median fell from 1.353 to 1.289 mm. The latter designs traded a modest increase in median linear half-width (from 0.235 to 0.243 mm) for lower sensitivity to rotation. Even after this change the bound remained wide.

\section{Results for finite rotation and reference faults}
\subsection{How much of the rotation allowance is needed?}
We evaluated~\eqref{exactrotation} on every nominal optimal triple. The three eigenvectors provide a finite set of extremal directions. We rotated the nominal points directly about each of these axes and recomputed the measured offsets. The largest absolute error agreed with the spectral maximum within $10^{-8}$ mm on each of the 324 task--angle pairs. This is a consistency check between two computations on the same geometry.

\begin{table*}[tb]
\centering\small
\caption{Finite-rotation calculations in mm. The first three numerical columns describe only the additional error from rotation on the original triple. The next three report total half-widths including the bounded additive errors. Each entry is the median of a task-level quantity. Changed counts the tasks selecting a different triple under the centred criterion.}
\label{tab:sharp}
\begin{tabular}{@{}lrrrrrrr@{}}
\toprule
&\multicolumn{3}{c}{Rotation contribution} & \multicolumn{3}{c}{Total half-width} & \\
\cmidrule(lr){2-4}\cmidrule(lr){5-7}
Angle & 12 axes & All axes & Triangle bound & Unshifted & Centred & Reselected & Changed\\
\midrule
$0.5^\circ$ &0.0043&0.0045&0.0114&0.240&0.237&0.237&0\\
$2^\circ$ &0.0687&0.0727&0.1831&0.310&0.272&0.269&13\\
$5^\circ$ &0.4289&0.4540&1.1442&0.663&0.452&0.421&61\\
\bottomrule
\end{tabular}
\end{table*}

The twelve prescribed axes supplied useful stress cases but did not cover the entire range. Across tasks the ratio of the largest sampled error to the analytical maximum had a median of 0.968 and a minimum of 0.845. The ratio is the same at all three nonzero angles because the factor $1-\cos\theta$ cancels. At $5^\circ$ the largest absolute gap for an individual task was 0.042 mm. Using the maximum over the twelve directions as a guaranteed bound would therefore have been unjustified even within the synthetic model.

The triangle bound has the opposite limitation. At $5^\circ$ the median paired ratio of the spectral contribution to the triangle allowance was 0.351. The difference is explained by cancellation between samples that rotate together. The more extreme the extrapolation weights, the more difficult it is to infer the net effect by adding unsigned pointwise contributions. The analytic result still assumes fixed correspondences. Neither bound accounts for a wrong region assignment.

Of the 108 signed moment matrices $J$, 84 yielded an attainable range limited to one side of zero, counting zero itself as an endpoint. In these cases subtracting the middle of the range removed half of the additional allowance. At $2^\circ$ the number of tasks satisfying the 0.25 mm design criterion rose from 30 to 43 after this correction. Reselecting the references reduced the median width slightly further but did not increase this count. At $5^\circ$, only two tasks met the criterion even with reselection.

\begin{figure}[tb]
\centering
\begin{tikzpicture}[x=3.55cm,y=.64cm,font=\footnotesize]
\foreach \x in {0,.4,.8,1.2}{\draw[black!15] (\x,0)--(\x,5.35);
\node[below] at (\x,0) {\x};}
\foreach \y/\v/\name/\col in {4.8/1.353/Triangle/gray,3.8/.663/Spectral/pose,2.8/.452/Centred/forward,1.8/.421/Reselected/target,.8/.235/Linear/black}{
\node[anchor=east] at (0,\y) {\name};
\fill[\col!82] (0,\y-.23) rectangle (\v,\y+.23);
\node[right] at (\v,\y) {\v};}
\draw[dashed] (.25,0)--(.25,5.35);
\node at (.73,-.98) {Median total half-width (mm)};
\end{tikzpicture}
\caption{Alternative allowances for a residual rotation of at most $5^\circ$. The dashed line denotes 0.25 mm. The last row ignores rotation and is included to show the cost of allowing it.}
\label{fig:angle}
\end{figure}
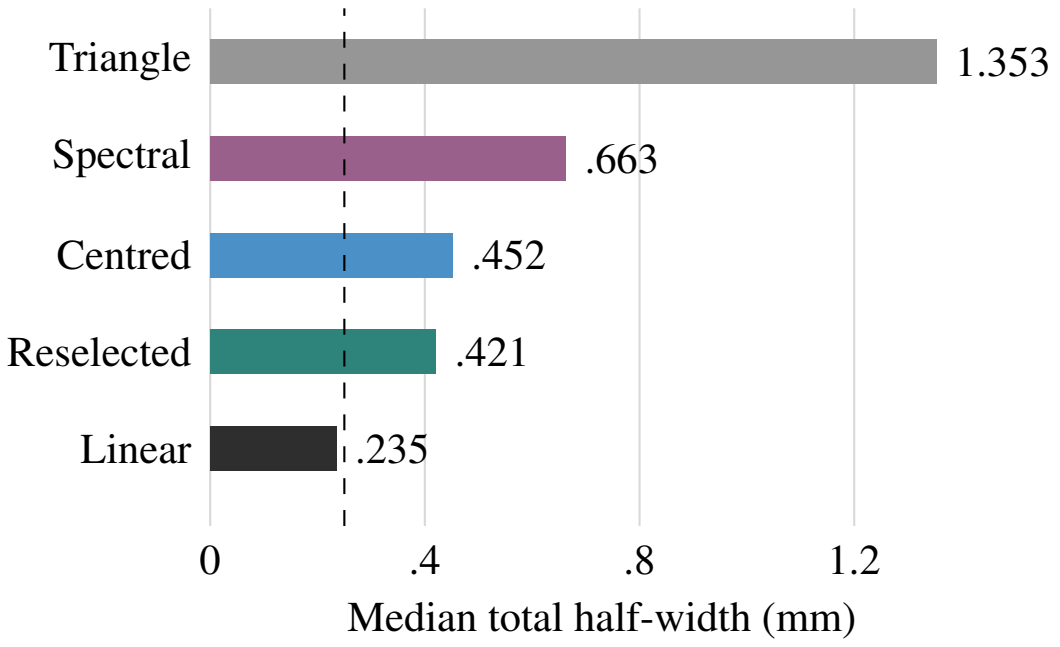

Figure~\ref{fig:angle} separates changes to the allowance, the centre and the selection. The first three rows all use the original linear design. The fourth changes the triple. The final row is a reference value for linear motion only. Differences of medians in the figure need not equal medians of the corresponding paired differences. At $5^\circ$ most of the gain over the triangle bound came from changing the analysis of the observed samples. The remaining uncertainty is still large relative to the example specification.

\subsection{Choosing five regions for different failure modes}
We held the acquisition budget at five groups and compared the three objectives $R_0,R_1,R_2$. For each of the 2,002 subsets we looked up the five four-group and ten three-group scores already calculated for the same task. Taking the maximum over the relevant subcollections implements~\eqref{del}. This avoids solving a new set of linear systems for every possible deletion.

\begin{table}[tb]
\centering\small
\caption{Five-group design comparison. Rows indicate the criterion minimized during selection. Columns give the median worst-case error in mm under each evaluation condition. Bold entries are the column minima.}
\label{tab:loss}
\begin{tabular}{@{}lrrr@{}}
\toprule
Selection & Clean & One lost & One faulty\\\midrule
Clean &\textbf{0.134}&0.521&1.360\\
Known loss &0.185&\textbf{0.279}&1.269\\
Hidden fault &0.226&0.405&\textbf{0.633}\\
\bottomrule
\end{tabular}
\end{table}

The three choices have different practical consequences. All 108 nominal designs meet the planning criterion with clean observations, but only one still meets it after the least favourable known loss. When selection anticipates a known loss, 38 designs meet the criterion after any single deletion. The price is that only 92 meet it under clean conditions. For an unknown faulty region none of the tested five-region designs guarantees 0.25 mm. Even the smallest optimized value of $R_2$ was 0.356 mm.

The nominal choice differed from each robust choice in every task. The two robust options agreed in three tasks. Compared with the nominal choice, the median paired improvement factor was 1.80 for known loss and 2.25 for a hidden fault, measured as the original radius divided by the redesigned radius. These ratios quantify the benefit under the assumed failure condition. They do not account for the probability that the condition occurs.

\subsection{One part, three acquisition plans}
Consider again the elongated surface with patch direction 4 and radius $12^\circ$. The three-region design in Fig.~\ref{fig:example} was selected for a clean scan. Table~\ref{tab:exampleloss} uses the same candidate numbering and a budget of five regions. Having two extra regions does not automatically give useful redundancy.

\begin{table}[tb]
\centering\footnotesize
\caption{A single task with alternative five-region plans. All three scores are in mm. The final column allows one hidden fault.}
\label{tab:exampleloss}
\begin{tabular}{@{}llrrr@{}}
\toprule
Plan & Indices & $R_0$ & $R_1$ & $R_2$\\\midrule
Clean & 1, 5, 9, 12, 13 &0.108&0.259&0.862\\
Known loss &0, 3, 4, 8, 13 &0.171&0.199&1.443\\
Hidden fault &0, 3, 9, 10, 13 &0.153&0.223&0.393\\
\bottomrule
\end{tabular}
\end{table}

For this task, optimizing the known-loss criterion increases the hidden-fault score from 0.862 to 1.443 mm. The selected regions constrain the target effectively in every four-region subset while retaining a weak three-region subset. The hidden-fault plan reduces this weakness. Relative to the known-loss plan it also happens to improve nominal precision in this particular example, even though its median nominal precision over the whole grid is worse. The choice depends on the actual part and the permitted fault model.

\subsection{Constructing data at the worst-case ambiguity}
An exhaustive search over designs verifies the arithmetic of the objective but does not test whether its value can actually occur. We therefore constructed a data record for each of the three selected designs in each task. For a five-group design, let $T$ be its worst triple, $M_T$ the corresponding matrix and $h_T$ its bound. At zero patch and common reference readings choose
\begin{equation}
 z_\pm=\pm M_T^{-1}g/h_T,\qquad
 e_{P,\pm}=\pm s^2u/h_T.
\end{equation}
On one of the remaining groups record the prediction from $z_+$ and on the other record the prediction from $z_-$. This gives a single observation vector. Each sign explains the whole vector if the group assigned to the opposite sign is removed. The means have opposite signs because a positive pose and positive patch error require a negative true displacement to keep the observation at zero.

We evaluated the conditional intervals for all five possible single omissions. In each of the 324 constructions the enclosing interval had endpoints $-h_T$ and $h_T$ within $10^{-7}$ mm. This check uses the full data and the interval solver. It exercises the extension step of the proof, which would be missed by a test comparing only information matrices.

\subsection{Systematic offsets confined to one group}
The extremal construction chooses the readings to maximize ambiguity. A simpler failure pattern is a uniform offset within one reference region. To test it, we retained the nominal five-region design for each task, set the true patch mean and all clean offsets to zero, and added the same positive offset to all eight rows of one group. We moved the affected group through the five possible locations. Seven magnitudes gave $108\times5\times7=3{,}780$ records. Reversing all signs gives the same counts by symmetry.

\begin{table*}[tb]
\centering\small
\caption{Constant-offset trials, 540 records per magnitude. The ordinary fit uses all five groups. The fault model tests all five single omissions. A miss is a feasible ordinary interval excluding the true mean of zero. Unique counts records with exactly one feasible omission. Clear counts records in which the union lies within $\pm0.25$ mm. The final column is the median across tasks of the mean enclosing half-width over five fault locations.}
\label{tab:injection}
\begin{tabular}{@{}rrrrrrrr@{}}
\toprule
&\multicolumn{3}{c}{Ordinary fit}&\multicolumn{4}{c}{One unknown faulty group}\\
\cmidrule(lr){2-4}\cmidrule(lr){5-8}
Offset (mm)&Infeasible&Miss&Contains zero&Feasible omissions&Unique&Clear&Half-width (mm)\\
\midrule
0.03 &0&0&540&2700&0&1&0.520\\
0.06 &0&0&540&2700&0&1&0.519\\
0.12 &0&96&444&2700&0&1&0.515\\
0.24 &67&363&110&2652&0&1&0.511\\
0.48 &407&131&2&1740&60&56&0.423\\
0.96 &539&1&0&692&419&161&0.371\\
1.92 &540&0&0&547&533&182&0.349\\
\bottomrule
\end{tabular}
\end{table*}

At 0.12 mm, all ordinary fits were feasible, yet 96 of the resulting intervals excluded zero. At 0.24 mm the number of misses rose to 363. Only 67 of the 540 records triggered the residual check. As the offset increased further, infeasibility became the most common outcome. The smaller miss count at 1.92 mm is explained entirely by rejection of every record.

The single-fault union contained the true mean in all trials. In this experiment that property follows from a known clean subset, since omitting the perturbed region leaves all zeros. The more informative result is the number of remaining explanations. Up to and including 0.12 mm, every one of the 2,700 omissions per magnitude was feasible. Even at 0.24 mm no record singled out the affected region. At 1.92 mm, 533 of 540 records admitted just one omission.

The last two columns of Table~\ref{tab:injection} describe the consequence for decisions. At small offsets most records remained inconclusive despite a true mean of zero. With a large fault, more incorrect omission hypotheses became inconsistent, and the enclosing interval often narrowed. These narrower intervals do not imply that a larger error improves the measurement. They reflect how much can be inferred about the fault location. A known loss and a uniquely identified fault leave the same four clean groups in this particular test.

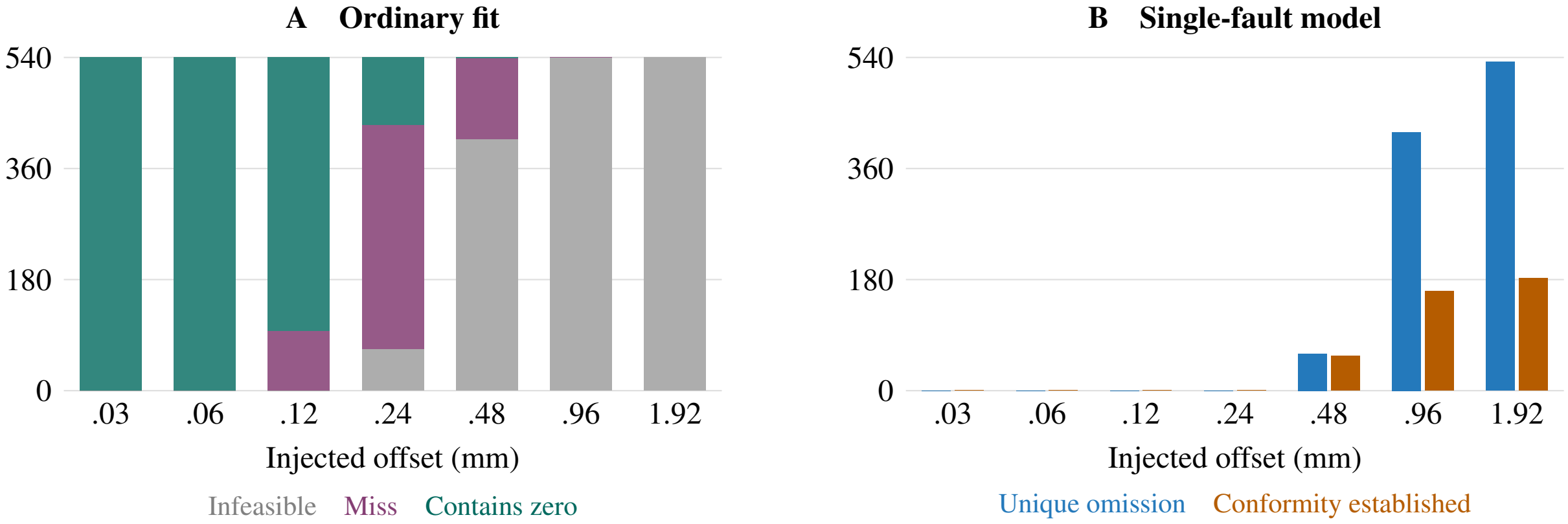
\begin{figure*}[tb]
\centering
\begin{tikzpicture}[x=1cm,y=1cm,font=\small]
\begin{scope}[x=.96cm,y=.0063cm]
\foreach \y in {0,180,360,540}{\draw[gray!25] (.5,\y)--(7.5,\y);\node[left] at (.5,\y){\y};}
\foreach \i/\a/\b/\t in {1/0/0/.03,2/0/0/.06,3/0/96/.12,4/67/363/.24,5/407/131/.48,6/539/1/.96,7/540/0/1.92}{
\fill[target!80] (\i-.33,0) rectangle (\i+.33,540);
\fill[pose!85] (\i-.33,0) rectangle (\i+.33,\a+\b);
\fill[black!32] (\i-.33,0) rectangle (\i+.33,\a);
\node[below] at (\i,0) {\t};}
\node[font=\bfseries\small] at (4,600) {A\quad Ordinary fit};
\node at (4,-113) {Injected offset (mm)};
\node[font=\footnotesize] at (4,-187) {\textcolor{gray}{Infeasible}\quad\textcolor{pose}{Miss}\quad\textcolor{target}{Contains zero}};
\end{scope}
\begin{scope}[shift={(8.6,0)},x=.96cm,y=.0063cm]
\foreach \y in {0,180,360,540}{\draw[gray!25] (.5,\y)--(7.5,\y);\node[left] at (.5,\y){\y};}
\foreach \i/\a/\b/\t in {1/0/1/.03,2/0/1/.06,3/0/1/.12,4/0/1/.24,5/60/56/.48,6/419/161/.96,7/533/182/1.92}{
\fill[forward] (\i-.33,0) rectangle (\i-.02,\a);
\fill[nomode] (\i+.02,0) rectangle (\i+.33,\b);
\node[below] at (\i,0) {\t};}
\node[font=\bfseries\small] at (4,600) {B\quad Single-fault model};
\node at (4,-113) {Injected offset (mm)};
\node[font=\footnotesize] at (4,-187) {\textcolor{forward}{Unique omission}\quad\textcolor{nomode}{Conformity established}};
\end{scope}
\end{tikzpicture}
\caption{Effect of the offset magnitude on 540 trials per level. Panel A partitions the trials into three outcomes. Panel B counts two events that can overlap. A unique omitted group does not guarantee sufficient precision to establish conformity.}
\label{fig:injection}
\end{figure*}

\section{Discussion and limitations}

\subsection{Selecting a rule for a particular inspection}
Consider a process in which five regions can be acquired without repositioning the object. The outlet patch has a specified mean tolerance and the measurement system sometimes flags a region as incomplete. A meaningful choice of design depends on whether that flag can be trusted. If faults are reliably labelled before measurement, protecting against one lost group may be sufficient. If incorrect measurements can remain unflagged, the comparison in Table~\ref{tab:loss} shows why the same choice may fail.

For the individual part in Table~\ref{tab:exampleloss}, take zero readings and the illustrative limit $\tau=0.25$ mm. The nominal design gives $[-0.108,0.108]$ mm with every region available. Its least favourable known loss gives a half-width of 0.259 mm. A zero measured deviation is then inconclusive. Selecting for a known loss reduces the corresponding half-width to 0.199 mm. Under the hidden-fault assumption the score of even the best five-region design for that task is 0.393 mm. This last number describes the worst possible record, so it is not the conditional half-width at zero readings. With zero readings every omission remains feasible and the union is centred at zero. Its half-width equals $R_1$, which is 0.223 mm for the hidden-fault design. The distinction changes which decisions can be justified for a measured part.

\subsection{Connecting the measurement to a build record}
For a printed part, the minimum useful record includes the nominal geometry revision, the patch and reference definitions, the direction of the surface normals and the physical coordinate transform. It should also identify which references were visible, which omissions were considered, and what uncertainty bound was in force. If a revised geometry changes the patch centroid while preserving the reference sites, the reference fit can remain numerically unchanged while the target vector $g$ changes. A previously computed interval can therefore lose its relevance without a change in scanner output.

Three quantities should be kept separate when reporting such a test. The estimated mean is a signed length. Its conditional half-width measures ambiguity among explanations of the current observations. The planning radius describes the largest error allowed before those observations are available. Treating all three as geometric deviations obscures which part of an inspection needs improvement. A large measured value can justify investigating the manufacturing process. A large radius can instead call for a better measurement arrangement.

\subsection{Limits of the evidence}

The feasible interval separates two design decisions. The first is whether the reference geometry constrains the component of pose relevant to the patch. The second is whether the assumed measurement errors are small enough to support a decision. An inspection system can screen candidate designs using $h_D$, acquire the selected references and then compute the conditional interval. If the remaining uncertainty straddles a limit, additional reference regions can be ranked using~\eqref{decrease}, provided the enlarged experiment is covered by the same error budget.

The analytical surfaces isolate geometric effects but omit occlusion, correspondence failures, nonuniform mesh sampling and real process distortions. The experiment fixes a joint energy budget even when increasing the sample count. Independent errors of fixed variance per point would require another model. Correlated systematic errors outside the chosen modes, particularly true distortions on reference regions, may be wrongly attributed to pose. A lower error bound for this scalar target cannot guarantee better full-surface reconstruction.

A physical evaluation would require an independently characterized reference artefact, repeated scans after repositioning, and patch means measured by a separate traceable procedure. The mode basis, energy bound and admissible residual rotation should be set on calibration scans and frozen before evaluation. Held-out parts should then be used to report interval violations, inconclusive decisions, acquisition cost and failure of correspondence separately. Patient-specific geometry would require a further test on anatomically representative parts with accessible reference regions.

\section{Conclusion}
In a fixed-correspondence linear model the mean deviation of an arbitrary held-out patch has a sharp feasible interval. Its maximum half-width provides a design criterion that directly addresses the requested measurement. For the synthetic layouts considered here, optimizing pose volume left substantially more uncertainty in that measurement. The finite-rotation test also demonstrated that checking the reference residual alone can miss a breakdown of the linearization. For a fixed readout, the signed moment of the sampled geometry yields the exact contribution of bounded rotation. Unknown reference faults require a separate calculation. For one unlabelled fault, the overlap of two credible explanations determines the planning radius. Our constructions attain this ambiguity even when the true mean is the only requested output. The benefit of designing for this case comes at a measurable cost in nominal precision.

\paragraph{Reproducibility.} The reference implementation is printed in the appendix and is embedded as executable Python text in the \LaTeX{} source. Running it reproduces the test geometry and all numerical results without external data. All figure coordinates are included in the same source.

\paragraph{Use of AI tools.} OpenAI ChatGPT was used to help translate the manuscript into academic English. The authors reviewed and edited the translated text and take full responsibility for the content of the paper.

\bibliographystyle{plainnat}
\bibliography{references}

\onecolumn
\appendix
\section{Reproducible implementation}
\label{sec:code}
\noindent The four code blocks form one Python file in reading order. Extract the text between successive pairs of listing delimiters in \texttt{main.tex}, preserving indentation. Run with Python 3.12 and NumPy 2.3 in a writable directory. No patient records, mesh downloads or network services are needed. The indices of shapes, patch axes and reference groups start at zero.
\lstset{language=Python,basicstyle=\ttfamily\fontsize{8}{8.5}\selectfont,
numbers=left,numberstyle=\tiny\color{gray},numbersep=7pt,showstringspaces=false,
keywordstyle=\bfseries\color{pose},commentstyle=\color{target},stringstyle=\color{forward},
columns=fullflexible,keepspaces=true,breaklines=false,xleftmargin=16pt,frame=lines,framerule=.3pt,
rulecolor=\color{black!30},aboveskip=7pt,belowskip=4pt}
\subsection{Sampling, surface normals and information matrices}

\begin{lstlisting}[firstnumber=1]
# Extended analysis. Run with Python 3.12 and NumPy 2.3.
import os
os.environ["OPENBLAS_NUM_THREADS"] = "1"
import itertools as it
import numpy as np
import csv
from numpy.linalg import solve, norm, eigvalsh
def grid(n):
    j = np.arange(n)+.5
    z = 1-2*j/n
    a = j*np.pi*(3-np.sqrt(5))
    r = np.sqrt(1-z*z)
    return np.stack([r*np.cos(a),r*np.sin(a),z],1)
def cap(v,r,n):
    e = np.cross(v,[0,0,1])
    e /= norm(e)
    f = np.cross(v,e)
    u = grid(n)
    z = 1-(1-u[:,2])*.5*(1-np.cos(np.deg2rad(r)))
    q = u[:,:2]/norm(u[:,:2],axis=1)[:,None]
    return z[:,None]*v+np.sqrt(1-z*z)[:,None]*(q@np.stack([e,f]))
def surface(u,k):
    scale = np.array([[46,34,60],[50,46,54],[46,34,60]])[k]
    x,y,z = u.T
    rho = np.ones(len(u))
    dr = np.zeros_like(u)
    if k == 2:
        rho += .23*x*z+.15*y**3
        dr = np.stack([.23*z,.45*y**2,.23*x],1)
    p = rho[:,None]*u*scale
    n = (rho[:,None]*u-dr+(dr*u).sum(1)[:,None]*u)/scale
    n /= norm(n,axis=1)[:,None]
    a = np.column_stack([n,np.cross(p,n)/50])
    b = np.column_stack([np.ones(len(x)),2*x*y,2*x*z,2*y*z,
                         x*x-y*y,(3*z*z-1)/2])
    return p,n,a,b
def geometry(k,j,r):
    v = grid(12)[j]
    pool = grid(18)
    ctr = pool[np.argsort(pool@v)[:14]]
    P = surface(cap(v,r,48),k)
    D = surface(np.vstack([cap(w,5,8) for w in ctr]),k)
    return P,D
def moments(p,n):
    T = p[:,:,None]*n[:,None,:]
    return (T+T.transpose(0,2,1))/2
def quadratic(M,g):
    return solve(M,g[:,None])[...,0]
def radius(M,g):
    return np.sqrt(s*s/48+quadratic(M,g)@g)
def tiles(X):
    Z = X.reshape(14,8,12)/s
    return Z.transpose(0,2,1)@Z
def sample_ids(triples):
    return (triples[...,None]*8+np.arange(8)).reshape(len(triples),-1)
def extrema(T):
    eig = eigvalsh(T)
    v = eig-eig.sum(axis=-1,keepdims=True)
    lo = np.minimum(v[...,0],0.)
    hi = np.maximum(v[...,2],0.)
    return lo,hi
\end{lstlisting}

\clearpage
\subsection{Subset indexing, attainable extremes and baseline designs}
The three-group and four-group subcollections of a five-group design are indexed once. The function \texttt{witness} takes the least informative shared triple, extends its two extreme solutions to the remaining regions and checks the endpoints recovered from the same observed data. The function \texttt{baseline} continues on the following page.
\begin{lstlisting}[firstnumber=62]
s = .12
penalty = np.diag([0.]*6+[1.]*6)
sets = {k:np.array(list(it.combinations(range(14),k)))
        for k in [2,3,4,5,6,14]}
def contained(k):
    lookup = {tuple(a):i for i,a in enumerate(sets[k])}
    return np.array([[lookup[t] for t in it.combinations(a,k)]
                     for a in sets[5]])
sub4,sub3 = contained(4),contained(3)
def endpoints(X,g,Y):
    # Solve each of the five possible omission problems.
    lower,upper = [],[]
    for j in range(5):
        mask = np.arange(40)//8 != j
        a,b,ok = interval(X[mask],g,Y[mask])
        lower.append(np.where(ok,a,np.inf))
        upper.append(np.where(ok,b,-np.inf))
    return np.min(lower,axis=0),np.max(upper,axis=0)
def witness(X,g):
    # Build a pair of indistinguishable records attaining the diameter.
    keep = np.array([np.repeat(np.isin(np.arange(5),v),8)
                     for v in it.combinations(range(5),3)])
    matrices = np.array([penalty+X[t].T@X[t]/s**2 for t in keep])
    h = radius(matrices,g)
    i = h.argmax()
    z = solve(matrices[i],g)/h[i]
    y = np.zeros(40)
    lost = np.where(~keep[i])[0]
    y[lost[:8]] = X[lost[:8]]@z
    y[lost[8:]] = -X[lost[8:]]@z
    left,right = endpoints(X,g,y[:,None])
    assert abs(left[0]+h[i]) < 1.e-7 and abs(right[0]-h[i]) < 1.e-7
    return h[i]
def baseline(M,h,g,Xall,D,p,n,d,f,w,out,blocks):
    # Reproduce the pose-volume baseline, forward search and exchanges.
    _,large = np.linalg.slogdet(M)
    _,small = np.linalg.slogdet(M[:,6:,6:])
    out['pose'] = h[(large-small).argmax()]
    chosen = []
    for _ in range(3):
        available = [i for i in range(14) if i not in chosen]
        trial = penalty+sum(blocks[i] for i in chosen)+blocks[available]
        chosen.append(available[radius(trial,g).argmin()])
    start = np.where((sets[3]==sorted(chosen)).all(1))[0][0]
    out['forward'] = h[start]
    while True:
        same = np.isin(sets[3],sets[3][start]).sum(1)
        near = np.where(same==2)[0]
        best = near[h[near].argmin()]
        if h[best] >= h[start]-1.e-10:
            break
        start = best
    out['exchange'] = h[start]
    # Test rotations both along sampled axes and at spectral extrema.
    i = h.argmin()
    sel = D[i]
    T = moments(p,n).mean(0)-np.einsum('i,iab->ab',w[i],moments(d,f)[sel])
    _,Q = np.linalg.eigh(T)
\end{lstlisting}

\clearpage
\subsection{Rotation tests, measurement weights and error scales}
The first twelve axes test the linear approximation. The last three are eigenvectors used for a separate check of the rotation formula. The key \texttt{coarse} records only the additional allowance, whereas \texttt{sharp} and \texttt{shift} include the linear error. The function \texttt{task} continues on the following page.
\begin{lstlisting}[firstnumber=120]
    for deg in [.5,2,5]:
        angle = np.deg2rad(deg)
        err,fail,miss = [],0,0
        for u in np.vstack([grid(12),Q.T]):
            x,y,z = u
            K = np.array([[0,-z,y],[z,0,-x],[-y,x,0]])
            U = np.sin(angle)*K+(1-np.cos(angle))*(K@K)
            patch = ((p@U.T)*n).sum(1).mean()
            ref = ((d[sel]@U.T)*f[sel]).sum(1)
            delta = abs(patch-w[i]@ref)
            if len(err)<12:
                X = Xall[sel]
                l,r,ok = interval(X,g,ref[:,None])
                fail += int(not ok[0])
                miss += int(ok[0] and (l[0]>-patch or r[0]<-patch))
            err.append(delta)
        tag = str(deg)
        assert abs(max(err[-3:])-out['rotmax'+tag]) < 1.e-8
        out['sample'+tag] = max(err[:12])
        out['missrot'+tag] = miss
        out['failrot'+tag] = fail
        c = (norm(p,axis=1).mean()+(abs(w)*norm(d[D],axis=2)).sum(1))/2
        out['coarse'+tag] = c[i]*angle**2
        out['coarseopt'+tag] = min(h+c*angle**2)

def task(k,j,r):
    (p,n,A,B),(d,f,C,E) = geometry(k,j,r)
    out = dict(shape=k,axis=j,angle=r)
    X = np.c_[C,.06*E]
    g = np.c_[A,.06*B].mean(0)
    blocks = tiles(X)
    H = {}
    for m,S in sets.items():
        M = penalty+blocks[S].sum(1)
        H[m] = radius(M,g)
        out['best'+str(m)] = H[m].min()
        out['typical'+str(m)] = np.median(H[m])
        if m == 3:
            M3 = M
    h = H[3]
    opt = h.argmin()
    D = sample_ids(sets[3])
    w = np.einsum('ijk,ik->ij',X[D],quadratic(M3,g))/s**2
    T = moments(p,n).mean(0)-np.einsum('ij,ijab->iab',w,moments(d,f)[D])
    lo,hi = extrema(T)
    a = np.maximum(-lo,hi)
    b = (hi-lo)/2
    assert np.max(abs(np.einsum('ij,ijk->ik',w,C[D])-g[:6])) < 1.e-7
    # Fixed triple, worst rotation, and selection with a constant correction.
    for angle in [.5,2,5]:
        z = str(angle)
        c = 1-np.cos(np.deg2rad(angle))
        out['sharp'+z] = h[opt]+c*a[opt]
        out['shift'+z] = h[opt]+c*b[opt]
        out['reselect'+z] = min(h+c*b)
        out['change'+z] = int((h+c*b).argmin()!=opt)
        out['rotmax'+z] = c*a[opt]
    baseline(M3,h,g,X,D,p,n,d,f,w,out,blocks)
    out['oneside'] = int(lo[opt]*hi[opt] == 0)
    # Sensitivity to the assumed coefficient scale.
\end{lstlisting}

\clearpage
\subsection{Loss patterns, contamination trials and output}
The output file \texttt{inspection\_extended.csv} has one row per task. Reduce lengths by medians across rows and counts by sums. The two digits in each \texttt{risk} column identify design and evaluation criteria in that order.
\begin{lstlisting}[firstnumber=180]
    for beta in [0,.015,.03,.06,.12,.24]:
        label = str(beta)
        Xb = np.c_[C,beta*E]
        gb = np.c_[A,beta*B].mean(0)
        hb = radius(penalty+tiles(Xb)[sets[3]].sum(1),gb)
        out['beta'+label] = hb.min()
        out['fixed'+label] = hb[opt]
        if beta == 0:
            out['nomode'] = h[hb.argmin()]
        out['new'+label] = int(hb.argmin()!=opt)
    # Design for known loss and for one unlabelled fault.
    scores = [H[5],H[4][sub4].max(1),H[3][sub3].max(1)]
    for i,objective in enumerate(scores):
        chosen = objective.argmin()
        for l,value in enumerate(scores):
            out['risk'+str(i)+str(l)] = value[chosen]
        out['index'+str(i)] = chosen
        subset = sample_ids(sets[5][chosen:chosen+1])[0]
        assert abs(witness(X[subset],g)-scores[2][chosen]) < 1.e-7
    if k == 0 and j == 4 and r == 12:
        for i in range(3):
            print("example",i,sets[5][out['index'+str(i)]])
    # Fault trials on the nominal five-region design.
    S = sets[5][out['index0']]
    ix = sample_ids(S[None,:])[0]
    out.update(injections(X[ix],g))
    # Geometry check with full sampling and perturbed point allocation.
    signs = np.r_[np.ones(48),np.zeros(24)]
    F = np.vstack([A,C[D[opt]]])
    for lam in [.01,.1,.5,1,2,10]:
        weight = np.where(signs>0,lam**.5,1.)
        fit = np.linalg.lstsq(F*weight[:,None],signs*weight,rcond=None)[0]
        out['gain'+str(lam)] = 1-(F[:48]@fit).mean()
    return out
def interval(X,g,Y):
    M = penalty+X.T@X/s**2
    Z = solve(M,X.T@Y/s**2)
    res = np.sum((Y-X@Z)**2,0)/s**2+np.sum(Z[6:]**2,0)
    center = -g@Z
    delta = radius(M,g)*np.sqrt(np.maximum(0.,1-res))
    return center-delta,center+delta,res<=1
def injections(X,g):
    result = {}
    for amp in [.03,.06,.12,.24,.48,.96,1.92]:
        tag = str(amp)
        Y = amp*np.repeat(np.eye(5),8,axis=0)
        l,u,ok = interval(X,g,Y)
        result['rejected'+tag] = sum(~ok)
        result['miss'+tag] = sum(ok & ((l>0)|(u<0)))
        L,U = [],[]
        for bad in range(5):
            keep = np.arange(40)//8 != bad
            a,b,possible = interval(X[keep],g,Y[keep])
            L.append(np.where(possible,a,np.inf))
            U.append(np.where(possible,b,-np.inf))
            assert possible[bad] and a[bad]<=0<=b[bad]
        left = np.min(L,0)
        right = np.max(U,0)
        result['span'+tag] = np.mean((right-left)/2)
        result['unique'+tag] = sum(np.isfinite(L).sum(0)==1)
        result['feasible'+tag] = np.isfinite(L).sum()
        result['clear'+tag] = sum((left>=-.25)&(right<=.25))
    return result
rows = [task(*a) for a in it.product(range(3),range(12),[12,25,40])]
with open("inspection_extended.csv","w",newline="") as file:
    writer = csv.DictWriter(file,fieldnames=list(rows[0]))
    writer.writeheader()
    writer.writerows(rows)
\end{lstlisting}

\end{document}